\documentclass[10pt,twocolumn,letterpaper]{article}

\usepackage[pagenumbers]{cvpr} 
\usepackage[normalem]{ulem}

\usepackage{booktabs}
\usepackage{xcolor}
\usepackage{pifont}
\usepackage{multirow}
\usepackage{tabularx}
\usepackage{algorithm}
\usepackage{algpseudocode}

\definecolor{checkgreen}{RGB}{34, 150, 70}
\definecolor{crossred}{RGB}{210, 50, 50}

\newcommand{\cmark}{\textcolor{checkgreen}{\ding{51}}}
\newcommand{\xmark}{\textcolor{crossred}{\ding{55}}}
\newcommand{\pmark}{%
  \textcolor{orange!95!black}{%
    \raisebox{0.12ex}{\scalebox{0.78}{$\triangle$}}%
  }%
}

\makeatletter
\renewcommand{\paragraph}{%
  \@startsection{paragraph}{4}%
  {\z@}{-0.5em}{-0.5em}%
  {\normalfont\normalsize\bfseries}%
}
\makeatother

\definecolor{saffron}{rgb}{0.95,0.75,0.2}

\newcommand{\method}{\mbox{SELFPro}\xspace}

\usepackage{soul}

\definecolor{templatebg}{HTML}{FFF3B0}
\definecolor{subdivbg}{HTML}{DDF3DF}
\definecolor{codebg}{HTML}{EAEAEA}

\newcommand{\templateRep}{%
  \begingroup\sethlcolor{templatebg}\hl{Temp.}\endgroup}
\newcommand{\subdivRep}{%
  \begingroup\sethlcolor{subdivbg}\hl{Subdiv.}\endgroup}
\newcommand{\codeRep}{%
  \begingroup\sethlcolor{codebg}\hl{Code}\endgroup}

\definecolor{cvprblue}{rgb}{0.21,0.49,0.74}
\usepackage[pagebackref,breaklinks,colorlinks,allcolors=cvprblue]{hyperref}

\def\confName{CVPR}
\def\confYear{2027}

\title{\method: Single Image to Editable Element-Level Facade Programs}

\author{
Jiyeon Han $^{1}$,\; Hiroo Maruyama $^{1}$,\; Lang Sheng Yun $^{2}$,\;  Ali Mahdavi-Amiri $^{1}$,\; and Hao Richard Zhang $^{1}$,\\\
$^1$Simon Fraser University \quad $^2$ Glodon \\
{\tt\small {\{jiyeonh,hm146,ali\_mahdavi-amiri,haoz\}@sfu.ca, yunls@glodon.com}
}
}

\begin{document}

\makeatletter
\apptocmd{\@maketitle}{%
    \par\vspace{-2em}
    \begin{center}
        \includegraphics[width=\textwidth]{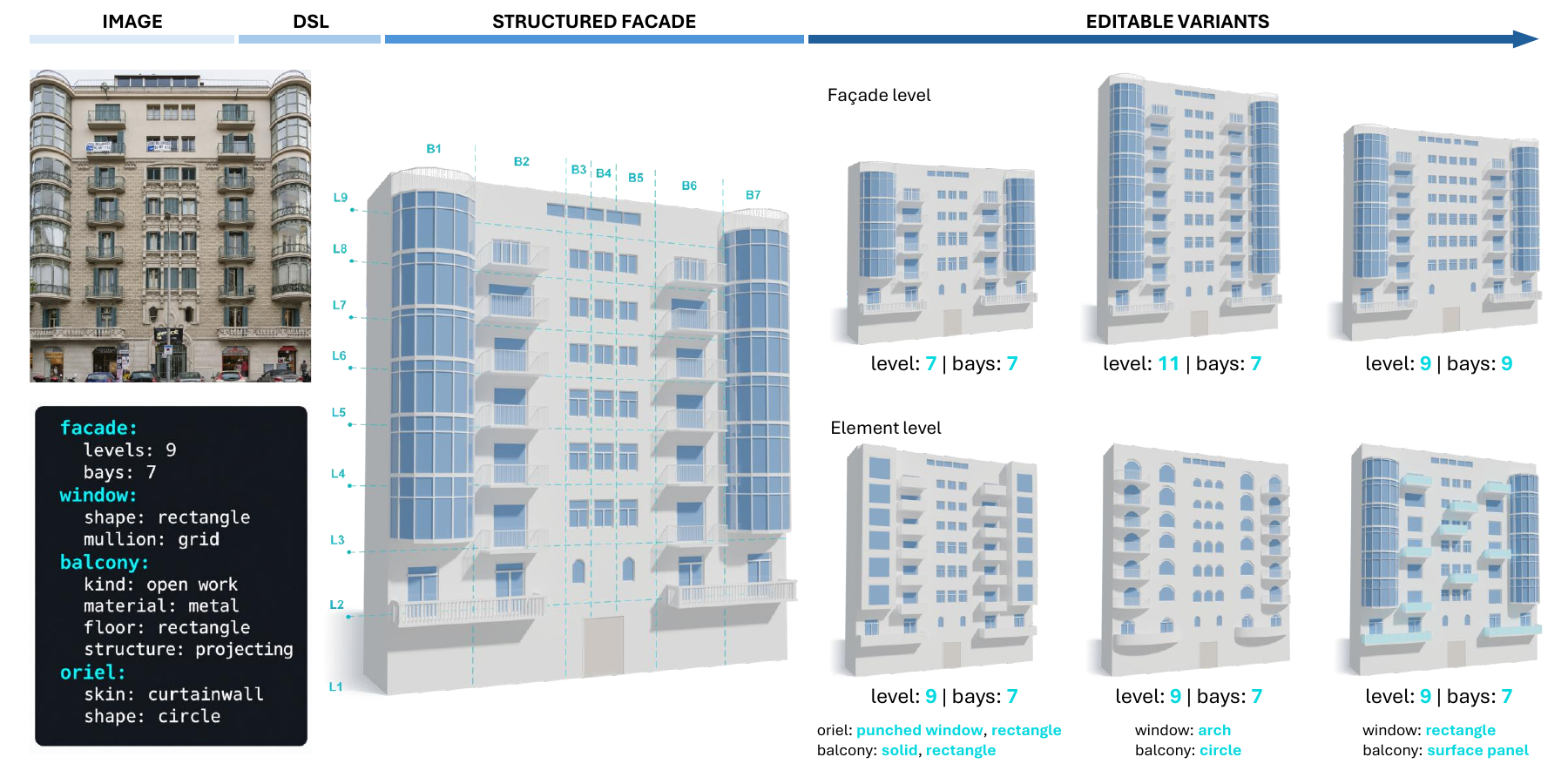}
        \captionof{figure}{\method recovers an editable facade program (left) from a single image, combining a floor-bay layout with element-level DSL programs for windows, balconies, and oriels shared across repeated instances. Compiling the program yields a structured 3D facade (center). Editing the program yields consistent variants, from layout changes (top right) to shared element-level edits (bottom right).}
        \label{fig:teaser}
    \end{center}
    \vspace{1em}
}{}{}
\makeatother

\maketitle
\begin{abstract}
We present \textbf{\method}, an inverse procedural modeling method that recovers an \textbf{editable facade program} from a \textbf{single image}, capturing both the global layout and the detailed structure of individual elements.
Unlike prior approaches limited to predefined assets or restricted parametric forms,
\method introduces a \textbf{hierarchical} representation combining facade-level layouts with \textbf{element-level} domain-specific languages (DSLs) for expressive modeling of complex window, balcony, and oriel forms. 
To recover this representation, \method combines automatic structural type identification with specialized inference schemes for different facade elements, leveraging architectural repetition and symmetry. By associating repeated instances with shared parametric programs, our method enables fine-grained and consistent editing of facade elements alongside global structural modifications.
Compared with a prior parametric baseline, our method offers greater expressiveness and improved structure recovery.
Against the frontier model GPT-6 Astra Light, \method places facade elements comparably and recovers window pane structure more accurately, while producing programs that need far fewer changes per edit, at about one-ninth the runtime.
\end{abstract}
    
\section{Introduction}
\label{sec:intro}

\begin{table*}[t!]
\centering
\caption{
Comparison with prior facade modeling methods.
Automatic facade layout recovery from images refers to
recovering facade layouts from photographs without requiring
pre-segmented semantic layouts.
For window structure representation,
\templateRep~denotes predefined configurations,
\subdivRep~denotes geometric subdivisions,
and \codeRep~denotes generated modeling code.
\cmark: supported, \pmark: partially supported, with limitations or manual intervention,
\xmark: not supported.
NA: no publicly available source code verified.
}
\label{tab:comparison}
\resizebox{\linewidth}{!}{%
\begin{tabular}{lcccccccc}
\toprule
\textbf{Capability}
& \shortstack{Müller\\'07}
& \shortstack{Xiao\\'08}
& \shortstack{Musialski\\'12}
& \shortstack{Wu\\'14}
& \shortstack{Nishida\\'18}
& \shortstack{Hu\\'22}
& \textbf{Astra}
& \textbf{Ours} \\
\midrule

Automatic Facade Layout Recovery from Images
& \cmark & \cmark & \pmark & \pmark
& \cmark & \xmark & \cmark & \cmark \\

Window Structure Representation
& \templateRep & \subdivRep & \subdivRep & \subdivRep
& \templateRep & \templateRep & \codeRep & \subdivRep \\


Automatic Element-type Grouping
& \cmark & \pmark & \pmark & \cmark
& \pmark & \xmark & \pmark & \cmark \\
 
Parametric Non-rectilinear Geometry Recovery
& \xmark & \xmark & \xmark & \xmark
& \cmark & \xmark & \cmark & \cmark \\

Diverse Balcony/Oriel Modeling
& \xmark & \xmark & \xmark & \xmark
& \xmark & \xmark & \cmark & \cmark \\

\midrule
Public Source Code
& NA & NA & NA & NA
& NA & \cmark & NA & \cmark \\

\bottomrule
\end{tabular}%
}
\end{table*}

Facade modeling has been a long-standing task in computer vision and graphics \cite{debevec1996modeling,wonka2003instant,mueller2007,xiao2008image,musialski2013survey}, with applications in architectural design, urban reconstruction, virtual environments, and digital content creation. In architectural design and building information modeling (BIM), the value of a facade model often lies less in its photorealism than in how readily it can be edited through a \emph{controllable, structured} representation. Appearance can then be factored out and addressed downstream, e.g., through geometry and texture detailization \cite{chen_siga23} on the compiled geometry. The facade editing may involve global structural changes, such as adjusting floor and bay arrangements, or fine-grained geometric changes to architectural elements, such as window shapes, muntin configurations, and balcony railing types. Achieving this level of controllability requires recovering not only the overall facade layout but also the underlying parametric structures of individual architectural elements.

Prior work on structured facade inference exhibits three principal limitations with respect to this goal. Facade parsing in computer vision often focuses on 2D semantic segmentation \cite{martinovic2012three,liu2017deepfacade,femiani2018facade,wang2024rtfp} rather than editable element structure. Procedural and parametric methods do recover editable representations, but they rely on predefined asset libraries or structural categories, rectangular subdivisions, or coarse geometric attributes \cite{mueller2007,musialski2012,wu2014,nishida2018,dehbi2017statistic,plocharski2024,hu2022}, which limit the facade element geometry they can express.
Identifying which facade elements share an internal structure also typically depends on pre-segmented and regularized layouts \cite{wu2014}, user-guided subdivision and grouping \cite{musialski2012}, or interactive selections \cite{hu2022}. This task is inherently ambiguous as elements of similar size may differ in internal configuration, while structurally identical elements may look different because of reflections, occlusions, or detection errors. 
Overall, automatically recovering structurally expressive representations of diverse architectural elements, including windows, balconies, and oriels, while identifying their repetitions from facade images remains challenging.

\begin{figure*}[t!]
        \centering
    \includegraphics[width=\linewidth]{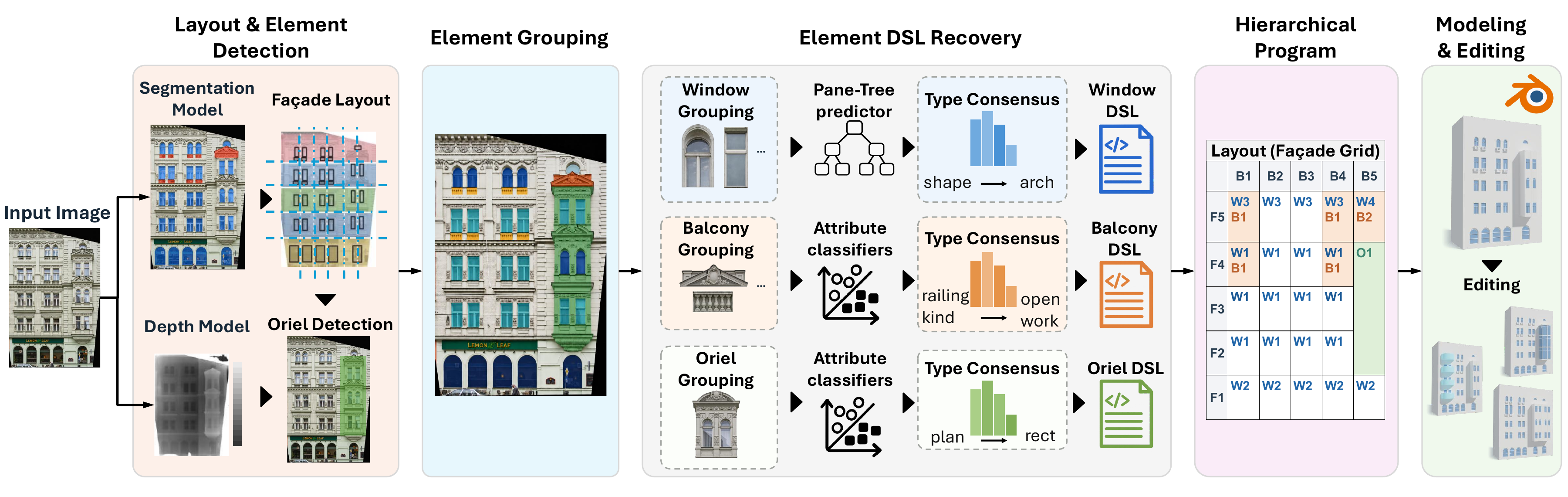}
    \caption{Overview of our framework for editable parametric 3D facade modeling from a single image. Semantic segmentation and depth estimation guide facade layout recovery and element detection. Elements are grouped based on structural similarity, appearance, and spatial relationships. Element-specific DSLs are then recovered using a pane-tree predictor for windows and attribute classifiers for balconies and oriels. The recovered DSLs are combined with the facade layout to generate an editable procedural 3D model, supporting structural edits to facade layouts and shared element types.}
    \label{fig:pipeline}
\end{figure*}

In this work, we present \emph\method, an inverse procedural modeling method for \emph{element-level, parametric} recovery of 3D facade structures, in the form of \emph{editable programs}, from a \emph{single image}. We introduce a hierarchical representation that combines a facade-level layout specification with specialized domain-specific languages (DSLs) for different facade elements. The facade-level specification describes floor and bay organization, element placement, and references to shared element programs. At the element level, the DSLs capture the characteristic geometric structures of windows, balconies, and oriels. Specifically, the window DSL supports curved boundary profiles and compositional subdivisions in the interior, while the balcony and oriel DSLs represent diverse geometric configurations through element-specific parameters and construction rules.

Following standard BIM practice, we treat facade elements as distinct component classes, since they differ in how they appear and repeat. To this end, we develop a category-specific pipeline that pairs each element DSL with an inference scheme suited to its visual cues, recovering shared structure across repeated elements and using symmetry to promote consistency.
%
%
%
For windows, we perform structure-aware repetition discovery, grouping instances by geometric evidence from image cues and refining the grouping with predicted structural features and symmetry, without manually specified groups or type correspondences. A recursive pane-tree predictor then recovers each window's structure. Balconies are grouped by appearance and classified by railing type, plan shape, and configuration. Oriels, which may span several floors and bays, are located by predicting their occupied floor--bay cells from monocular depth and open-vocabulary detections of oriel-like structures, and classified by plan shape and skin type. 
These predictions for individual windows, balconies, and oriel cells are then aggregated by consensus within each window group, each balcony group, and the oriel cells of a facade, yielding one shared program per element type.
Finally, the reconstructed elements are integrated with the global facade structure to produce a unified parametric 3D model.

Our hierarchical representation equips the recovered facade programs with the controllable editing that we set out to achieve. As the representation separates facade layout from element programs, users can edit global arrangements and individual element structures independently. Shared programs across repeated instances further allow one edit to an element type to propagate to all its instances, enabling aggregate, type-level edits with consistency.

%
%

Our main contributions are summarized as follows:
\begin{itemize}

    \item A \emph{hierarchical facade program} representation that combines a facade-level layout with \emph{reusable element-level DSLs}, expressing curved window profiles, compositional pane subdivisions, and diverse balcony and oriel forms, while supporting fine-grained and aggregate editing.
    
    \item A category-specific pipeline that uses \emph{structural priors}, namely architectural repetition and symmetry, to infer shared programs for repeated windows, balconies, and oriels.
    
    \item A recursive pane-tree predictor, trained on windows sampled from our DSL, that infers window pane layouts without relying on predefined structural categories.

\end{itemize}

We evaluate \method on real facade images. Compared with the publicly available parametric method of Hu et al.~\cite{hu2022}, it offers greater expressiveness and improved structure recovery, while also capturing balconies, oriels, and the facade layout, enabling a richer structural representation than typically supported by prior parametric methods.


Advanced frontier models such as GPT-6 Astra Light (or just Astra) can generate 3D facades and modeling code directly from images, following earlier LLM-driven 3D code generation~\cite{sun2025threeDGPT,hu2024scenecraft,huang2024blenderalchemy}. However, Astra's code is specific to one facade and builds elements from generic primitives reused across categories, such as balconies, cornices, and parapets. An edit therefore often requires re-anchoring hard-coded positions and indices or writing new geometry code. On 100 test facades, \method places facade elements comparably to Astra and recovers window pane structure more accurately. Across floor, bay, window-type, balcony-type, and oriel-type edits, it needs substantially fewer changes per edit, and it runs almost nine times faster.

\section{Related Work}

\paragraph{Procedural and Image-based Facade Modeling.}
Early architectural modeling approaches employed manually specified geometric primitives \cite{debevec1996modeling} or procedural shape grammars \cite{wonka2003instant,muller2006procedural}. \citet{mueller2007} introduced image-based procedural facade modeling through automatic repetition detection and hierarchical subdivision. \citet{teboul2011shape} employed reinforcement learning to parse facade images into hierarchical grammar trees. \citet{wu2014} inferred reusable split grammars from pre-segmented facade layouts, while \citet{plocharski2024} adopted a transformer-based approach for grammar inference.

\paragraph{Element-level Modeling and Grouping.}
\citet{xiao2008image} recovered shared window structures through template matching and recursive rectilinear subdivision. \citet{musialski2012} combined automatic splitting and grouping with interactive modeling, enabling synchronized edits at the cost of user intervention. \citet{nishida2018} selected predefined window grammars with fixed internal parameters, while \citet{hu2022} classified windows into predefined structural types and estimated their parameters, relying on interactive grouping. \citet{dehbi2017statistic} modeled balconies and oriels through geometric attributes and spatial relationships rather than internal structure.

Overall, prior work has addressed facade layout recovery, procedural element modeling, and structural editing, but often with restrictions on geometric expressiveness, input requirements, or manual intervention. As summarized in Table~\ref{tab:comparison}, our framework combines automatic facade layout recovery with expressive element-level procedural modeling and automatic element-type grouping. The resulting hierarchical representation enables structural editing at both facade and element levels, including synchronized editing of elements sharing the same structural type.
\section{Method}
\label{sec:method}


\begin{figure}
\centering
\includegraphics[width=\linewidth]{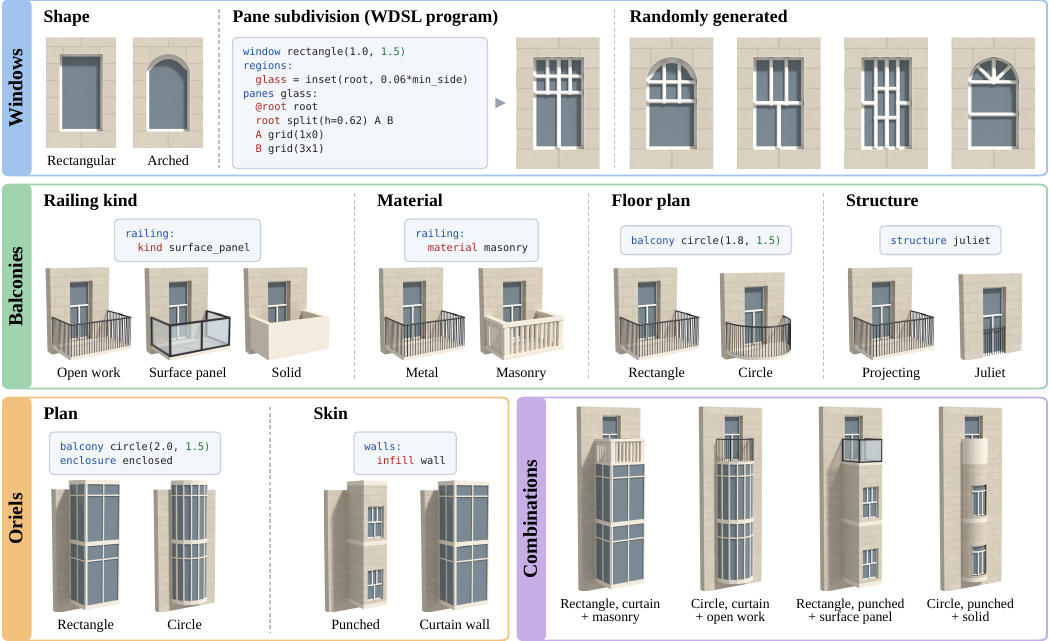}
\caption{Window, balcony and oriel elements of our pipeline.}
\label{fig:catalog}
\end{figure}

Given a single facade image, our method constructs a hierarchical procedural representation $\mathcal{F}=(\mathcal{L},\mathcal{P})$, comprising a facade layout $\mathcal{L}$ and reusable element programs $\mathcal{P}=\{P_t\}$ for windows, balconies, and oriels (\cref{fig:catalog}). As shown in \cref{fig:pipeline}, the pipeline recovers the layout, groups elements into types, infers one program per type, and compiles the result into an editable 3D model. Implementation details are provided in Supp.~\cref{supp:implementation}.

\subsection{Facade Layout Recovery}
\label{sec:facade_recovery}

\paragraph{Hierarchical facade representation.} A facade-level layout specifies \emph{where} elements occur, and element-level DSL programs specify \emph{how} each element type is constructed. The layout organizes the facade into floors and bays and assigns each instance to a program, with spans for elements that occupy several bays. Window programs define boundaries, frames and recursive pane subdivisions, and balcony and oriel programs their category-specific construction. Repeated instances reference the same program, so they are edited together. The DSL was designed manually, with LLM assistance in refining its specification, and is fixed at inference time.


\paragraph{Layout recovery.} Windows anchor the layout, since their repetition reveals the floors and bays most clearly. We detect windows with an open-vocabulary segmentation model~\cite{carion2026sam3} and remove duplicates and detections off the facade. Floor bands follow from the vertical window positions and bays from the horizontal gaps between windows, combined into a column grid shared across floors, with spans for floor-specific arrangements. Balconies are detected with the same model, filtered by geometric rules and placed on this grid. Oriels may span multiple floors and bays, so we represent them as occupied floor--bay cells. A gradient-boosted classifier predicts whether a facade contains oriels, while a cell-level classifier identifies the occupied cells. We decode these predictions into contiguous blocks, enforce reflection consistency (Fig.~\ref{fig:prior}(c)), and refine them using depth estimates and oriel masks from semantic segmentation. Metric dimensions are estimated assuming a mean story height of 3\,m.

\begin{table*}[t]
\centering
\caption{Results on the 100 test facades. Layout F1 compares floor-by-bay cells for windows and balconies and whole elements for oriels. Astra's balconies and oriels are its parts named as such, and for oriels also the parts standing more than 0.3\,m in front of the wall. Balcony attributes are scored on the 487 balconies that both our output and Astra's model, and oriel attributes on the 24 facades where both model an oriel. Bold marks the best value, and $^\dagger$ a statistically significant difference to the second best (Supp.~Sec.~\ref{supp:metrics}).}

\label{tab:main}
\setlength{\tabcolsep}{3.5pt}
\resizebox{\textwidth}{!}{%
\begin{tabular}{l ccc ccc cccc cc c}
\toprule
 & \multicolumn{3}{c}{\textbf{Facade level}} & \multicolumn{9}{c}{\textbf{Element level}} & \textbf{Complexity} \\
\cmidrule(lr){2-4} \cmidrule(lr){5-13} \cmidrule(lr){14-14}
 & \multicolumn{3}{c}{Layout F1 $\uparrow$} & \multicolumn{3}{c}{Window} & \multicolumn{4}{c}{Balcony} & \multicolumn{2}{c}{Oriel} & \\
\cmidrule(lr){2-4} \cmidrule(lr){5-7} \cmidrule(lr){8-11} \cmidrule(lr){12-13}
Method & Window & Balcony & Oriel
 & Shape $\uparrow$ & TED $\uparrow$ & Exact. $\uparrow$
 & Rail.  $\uparrow$ & Material $\uparrow$ & Floor $\uparrow$ & Struct. $\uparrow$
 & Plan $\uparrow$ & Skin $\uparrow$
 & Time (s) $\downarrow$ \\
\midrule
Hu et al.~\cite{hu2022} & -- & -- & -- & 0.475 & 0.695 & 0.454 & -- & -- & -- & -- & -- & -- & -- \\
Astra & 0.920 & \textbf{0.836} & \textbf{0.844} & \textbf{0.873} & 0.610 & 0.328 & \textbf{0.863} & \textbf{0.974}$^\dagger$ & 0.905 & \textbf{0.848} & 0.749 & 0.743 & 180.8 \\
Ours & \textbf{0.953}$^\dagger$ & 0.835 & 0.817 & 0.861 & \textbf{0.780}$^\dagger$ & \textbf{0.620}$^\dagger$ & 0.838 & 0.887 & \textbf{0.920} & 0.812 & \textbf{0.842} & \textbf{0.822} & \textbf{20.7}$^\dagger$ \\

\bottomrule
\end{tabular}}
\end{table*}



\subsection{Element Grouping}
\label{sec:element_grouping}

\begin{figure}
        \centering
    \includegraphics[width=\linewidth]{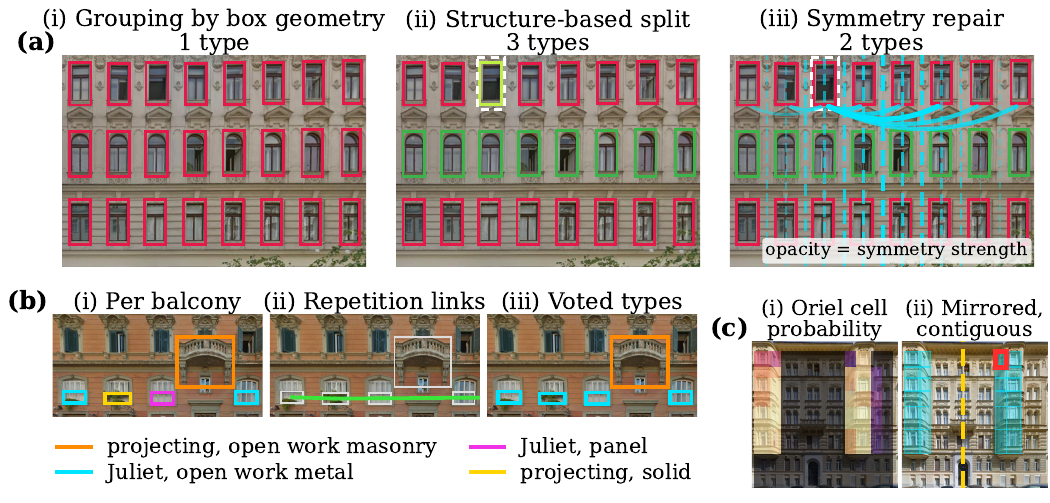}
    \caption{Grouping and geometric regularization in our pipeline. (a) Window grouping through box-based clustering, structural splitting, and symmetry-based refinement. (b) Repetition-based balcony grouping. (c) Symmetry-based oriel cell recovery.}
    \label{fig:prior}
\end{figure}

\paragraph{Windows.} As illustrated in Fig.~\ref{fig:prior}(a), we first cluster windows based on their bounding-box geometry using a Gaussian mixture model on normalized width, height, and aspect ratio. Windows of similar size may still differ in head shape or pane subdivision, while windows placed symmetrically are likely to share a type. We therefore split each group by the structural descriptors $f_i$ of the pane-tree predictor (\cref{sec:element_recovery}) using average-linkage clustering on cosine distance, while preserving windows that mirror each other within a floor or align in the same bay on adjacent floors. Inspired by the symmetry-based facade analysis of \citet{zhang2013symmetry}, we incorporate these geometric relationships as pairwise weights $w_{ij}$ in an occlusion-aware voting scheme, where the cost of assigning window $i$ to type $t$ is
\begin{equation}
C_i(t)=\alpha D_i(t)+\sum_{j\neq i}w_{ij}\mathbf{1}[t\neq\ell_j].
\label{eq:window_assignment}
\end{equation}
Here $D_i(t)$ is the mean cosine distance from $f_i$ to the members of type $t$, $w_{ij}$ the reflection support between windows $i$ and $j$, and $\ell_j$ the current type of window $j$. Each window takes its lowest-cost existing type.

\paragraph{Balconies.} The apparent size of a balcony varies strongly with viewpoint, so we cluster balconies by mean-pooled DINOv2~\cite{oquab2023dinov2} features instead. A repetition prior then links balconies aligned along the same floor or stacked within the same bay (Fig.~\ref{fig:prior}(b)), encouraging regularly repeated balconies to share a type.

\subsection{Element Program Recovery}
\label{sec:element_recovery}

Per-instance predictions are aggregated into one shared program per type, which also reduces individual errors.

For each window, the pane-tree predictor gives the frame and a hierarchical subdivision into terminal, grid or split regions. Each type takes the most frequent pane arrangement among its members, and the prediction of one member with that arrangement, preferably the medoid of the type, becomes the shared program.

For balconies, a classifier predicts the plan shape, railing kind and material of each balcony, and depth decides whether it projects from the wall or is a Juliet balcony. The class probabilities are averaged over the members of a type, and rooftop balconies are identified from their position in the layout.


Each oriel cell receives a plan shape from the balcony classifier and a skin, punched windows or curtain wall, from a skin classifier on DINOv2 features. All oriel cells of a facade form one type, and both attributes are voted over its cells. Punched-window skins carry the covered windows on their front panels, and curtain-wall skins replace them with glazing.

Architectures, losses and training data for these predictors are specified in Supp.~\cref{sec:supp_models}.

\subsection{Procedural 3D Modeling}
\label{sec:compilation}

A compiler in Blender builds the model directly from the representation, without photometric optimization. Windows of a type receive consistent dimensions, a common sill height per floor and a common center line per bay, and parameters not recoverable from the image, such as some depths and materials, use fixed settings. An LLM helped write the compiler code, but the compiler consists of fixed rules and uses no LLM at inference time.

\section{Experimental Results}

\begin{figure}
        \centering
    \includegraphics[width=\linewidth]{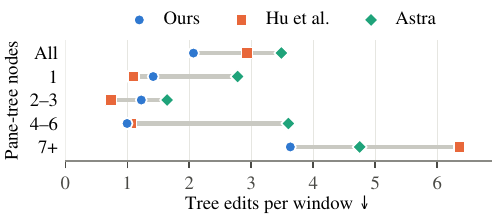}
    \caption{Raw number of tree edits per window, grouped by the number of nodes in the labeled pane tree. More nodes indicate a more complex pane structure.}
    \label{fig:ted}
\end{figure}

We evaluate the layout of each recovered facade, the structure and type of its elements, and its editability.

\subsection{Experimental Setup}
\label{sec:results_setup}

We test on 100 facade photos from CMP~\cite{tylecek2013cmp} and LSAA~\cite{lsaa}, manually labeled with window types, balcony attributes and oriels, whose buildings were not used for training or tuning. We compare with \citet{hu2022}, who recognize the pane structure of rectangular windows and receive our detections and types, and with Astra, which generates a complete 3D facade from a single image. We use its Light variant, the fastest and cheapest yet still strong one, to evaluate at scale (Supp.~Sec.~\ref{supp:baselines}). Our implementation uses SAM3~\cite{carion2026sam3} for segmentation and Depth Anything 3~\cite{depthanything3} for depth.
 Layout F1 checks whether each window, balcony and oriel sits in the right floor and bay. At the element level, we evaluate window shape using macro F1, pane structure using a normalized tree-edit-distance-based similarity score (TED) and exact match, and balcony and oriel attributes using macro F1. We additionally report pairwise F1 in Sec.~\ref{sec:results_ablation} to evaluate element grouping by comparing predicted groups against ground-truth groups. The test labels, baselines and metrics are detailed in Supp.~\cref{sec:supp_setup}.

\subsection{Facade-Level Evaluation}
\label{sec:results_facade}

\begin{figure*}
        \centering
    \includegraphics[width=\linewidth]{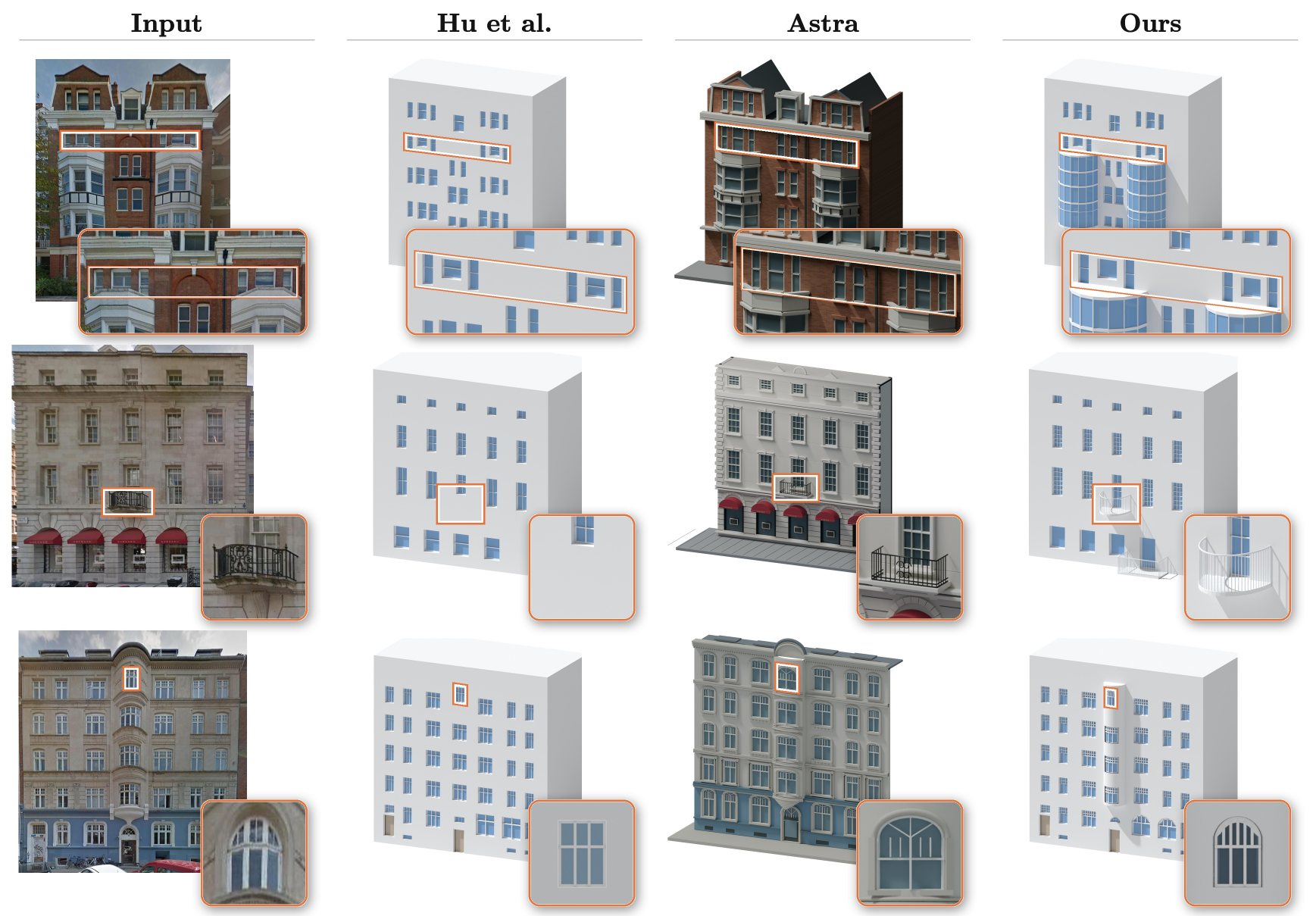}
    \caption{Qualitative comparison. Close-ups show the boxed regions. For \citet{hu2022}, we replace only our window structure recovery.}
    \label{fig:qual}
\end{figure*}

Our output places windows more accurately than Astra and balconies equally well, and falls slightly behind on oriels (\cref{tab:main}). Astra completes the whole facade, so it also models elements that are hard to see in the photo, such as a window behind a tree, and it recovers more of the photo's balconies (recall 0.87 against 0.83). It struggles where its own regularity overrides the photo. It pulls staggered windows into the main floors, where each counts once as missed and once as extra, and it extends balconies along a whole floor or adds a small rail under all windows where the photo has balconies on a few bays only.

Our output, on the other hand, follows the photo. Each floor and bay keeps its own height and width, so a window offset from the main rows, such as a staircase window half a story above them, keeps a floor of its own, and our output adds few balconies that the photo does not have (precision 0.84 against 0.81). Its failures come from what it does not detect or model. Windows behind balconies are never detected, balconies are lost on window columns we do not model or on bays modeled as oriels, where our program places no balcony, and an oriel the detector does not find becomes a flat window. Occasionally SAM3 also takes a sill or ledge for a railing and adds a balcony.

\paragraph{Runtime.} Measured from a cold start including model loading, our pipeline is almost nine times faster than Astra, and about 6\,s of its time goes into building and rendering the Blender model.

\subsection{Element-Level Evaluation}
\label{sec:results_elements}

\begin{figure*}[t!]
        \centering
    \includegraphics[width=\linewidth]{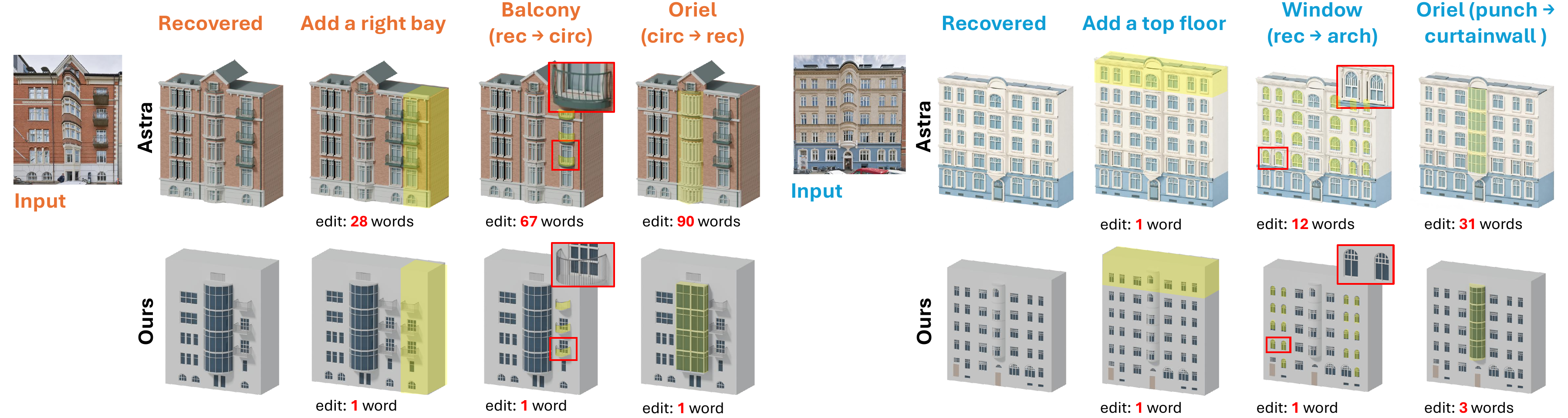}
    \caption{Editing comparison with Astra on two input photos. Numbers give the minimum number of words changed, counting each inserted, deleted or replaced word once. Yellow marks the edit, and red boxes show close-ups. A type edit changes every instance of that type. Because our floors and bays are ordered lists and elements share types, each edit shown takes 1--3 words, while Astra mostly needs 12--90 to re-anchor hard-coded positions and write new geometry code.}
    \label{fig:edit}
\end{figure*}

\paragraph{Window structure.} Our pane tree expresses arched boundaries and nested divisions, which \citet{hu2022} cannot. In the third row of \cref{fig:qual}, our output keeps an arched window with two vertical muntins in its body, while \citet{hu2022} give a rectangular window and Astra a single vertical muntin. With the same detections and types, we outperform \citet{hu2022} on all window measures. Astra draws outlines about as well as ours, but its pane structure is less accurate. \Cref{fig:ted} counts the tree edits needed per window. Our lead over \citet{hu2022} grows with the number of panes, and they need fewer edits only on trees of one to three nodes. Astra needs the most edits on small and medium trees, as it adds divisions to single-pane windows and confuses T-shaped with cross-shaped ones.

\paragraph{Balconies.} All four balcony attributes reach a macro F1 above 0.8. Astra scores higher on railing kind, material and structure, and ours on floor plan. In railing kind, the main confusion is an open-work railing read as a panel or parapet in a small crop. Most structure errors are projecting balconies with open-work railings, where depth sees the wall behind and the balcony becomes a Juliet balcony. The type vote spreads such errors, but it lets one correction fix every balcony of the type.

\paragraph{Oriels.} Our oriel plan and skin reach a higher macro F1 than Astra's on the 24 test facades where both methods model an oriel, and only our output represents oriels as editable elements with a plan and a skin. A dedicated skin model is far more accurate than the skin head of the balcony classifier, which calls every curtain wall punched (Supp.~\cref{supp:attr_sources}).

\begin{table}[t]
\centering
\caption{Average number of words changed per edit (lower is better). Results are averaged over applicable facades.}
\label{tab:edit}
\small
\setlength{\tabcolsep}{6pt}
\begin{tabularx}{\columnwidth}{@{}Xrrr@{}}
\toprule
Edit & Astra & Ours & \#Facades \\
\midrule
Floor count  & 8.9   & \textbf{1.0}  & 10 \\
Bay count    & 16.8  & \textbf{1.0}  & 10 \\
Window type  & 158.0 & \textbf{12.7} & 10 \\
Balcony type & 170.0 & \textbf{1.9}  & 7  \\
Oriel type   & 64.9  & \textbf{1.9}  & 5  \\
\bottomrule
\end{tabularx}
\end{table}



\subsection{Editing}
\label{sec:results_editing}

Our representation supports architectural-level editing of floors, bays, and shared element types rather than individual geometric primitives. At the facade level, the compiler regenerates the layout from modified floor and bay order lists (e.g., removing a bay ID from the bay list). At the element level, shared type definitions propagate edits across instances (\cref{fig:edit}).

We evaluate editability by counting the minimal number of modified words for five edit types across ten facades (\cref{tab:edit}). Most edits in our method require changing only one or two words, except window-type edits involving pane-rule modifications. Across all edit types, our method requires substantially fewer changes than Astra. For Astra, adding a floor is the cheapest edit, since floors are usually built in a loop, while adding a bay or changing an element type requires re-anchoring hard-coded positions or writing new geometry code. Furthermore, Astra constructs architectural elements from generic geometric primitives reused across categories, including balconies, cornices, parapets, and shopfronts, making it difficult to modify all instances of a particular element type consistently. Providing our DSL as a reference did not substantially improve Astra's editability, as detailed in Supp.~\cref{sec:supp_editing}.


\subsection{Ablation}
\label{sec:results_ablation}

All ablations change one component of the final pipeline at a time and cover the 100 test photos. Ablations of balcony and oriel rule choices are in Supp.~\cref{sec:supp_ablation}.

\paragraph{Grouping.}
\Cref{tab:abl_grouping} evaluates the contribution of each grouping component. Without grouping, elements are predicted independently, preventing edits from propagating across instances. For windows, grouping based on bounding-box geometry may merge structurally different windows. Incorporating predicted window structures improves grouping precision at the cost of recall, while symmetry-based refinement helps recover the lost recall. For balconies, the repetition prior groups recurring elements that appearance-based grouping fails to associate, with a slight reduction in railing kind and floor plan accuracy.

Overall, although grouping may sacrifice some individual prediction accuracy, it improves the structural consistency of the facade model by identifying shared element types for both windows and balconies. For windows, it also improves pane structure recovery by mitigating errors in individual predictions. These results highlight the importance of accurate element grouping for consistent procedural abstraction and synchronized editing.



\begin{table}
\centering
\caption{Grouping ablation. Pair F1 is measured against the labeled types, where a balcony type groups balconies with identical labels within a facade. Attribute scores are macro F1 of the type definitions. For balconies, scores are computed over all balconies modeled by our method, including those not modeled by Astra.}
\label{tab:abl_grouping}
\small
\setlength{\tabcolsep}{3pt}
\begin{tabular*}{\linewidth}{@{\extracolsep{\fill}}lcccc}
\toprule
Windows & Pair F1 & Shape & TED & Exact \\
\midrule
Each window alone & -- & 0.863 & 0.753 & 0.550 \\
Initial grouping & 0.742 & 0.690 & 0.760 & 0.591 \\
+ structure split & 0.664 & \textbf{0.870} & 0.768 & 0.583 \\
+ symmetry (ours) & \textbf{0.817} & 0.861 & \textbf{0.780} & \textbf{0.620} \\

\bottomrule
\end{tabular*}

\vspace{4pt}
\begin{tabular*}{\linewidth}{@{\extracolsep{\fill}}lccccc}
\toprule
Balconies & Pair F1 & Rail. & Mat. & Floor & Struct. \\
\midrule
Each balcony alone & -- & 0.847 & 0.910 & \textbf{0.953} & 0.806 \\
Initial grouping & 0.515 & \textbf{0.857} & \textbf{0.933} & 0.903 & 0.806 \\
+ repetition prior (ours) & \textbf{0.880} & 0.829 & 0.929 & 0.886 & \textbf{0.829} \\
\bottomrule
\end{tabular*}
\end{table}

\begin{figure}
        \centering
    \includegraphics[width=\linewidth]{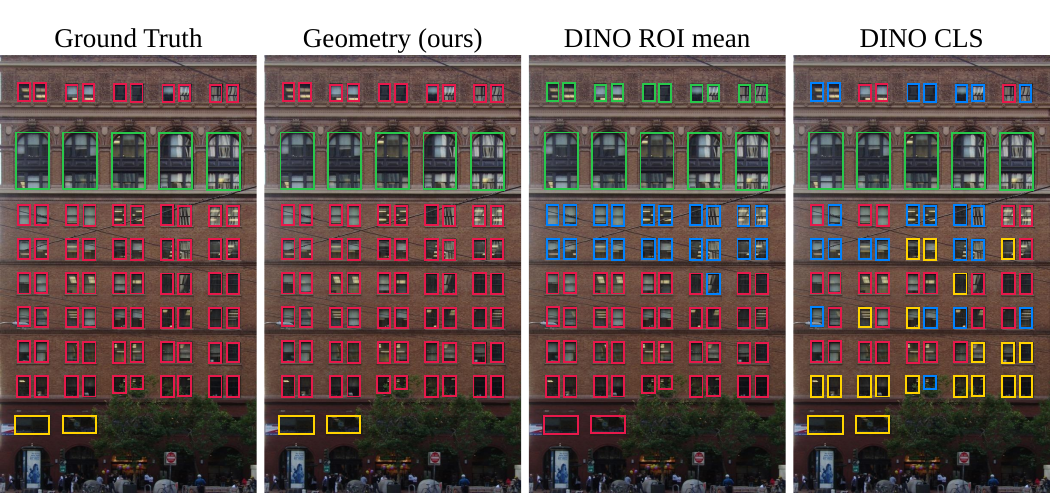}
    \caption{Initial window groups under different features. Each color is matched to its closest labeled type.}
    \label{fig:feature}
\end{figure}

\paragraph{Initial grouping feature.}
Replacing bounding-box geometry with DINOv2 features for initial window grouping changes the balance between precision and recall without improving pairwise F1 (\cref{tab:abl_feature}). As illustrated in \cref{fig:feature}, DINOv2 ROI features aggregated over window regions are more sensitive to spatial context, whereas CLS features extracted from individual window crops are more influenced by local appearance, such as shadows, curtains, and reflections. In contrast, bounding-box geometry explicitly captures window dimensions, providing a clearer initial separation and a reliable starting point for subsequent grouping.

\begin{table}
\centering
\caption{Initial window grouping features evaluated after the full pipeline. Pair P, R, and F1 denote pairwise precision, recall, and F1 between recovered and ground-truth groups.}
\label{tab:abl_feature}
\small
\begin{tabular}{lccc}
\toprule
Feature & Pair P & Pair R & Pair F1 \\
\midrule
Box geometry (ours) & 0.818 & 0.816 & \textbf{0.817} \\
DINOv2 ROI mean & \textbf{0.824} & 0.777 & 0.800 \\
DINOv2 CLS & 0.792 & \textbf{0.822} & 0.807 \\
\bottomrule
\end{tabular}
\end{table}



\paragraph{Oriel cell detection.} Per cell, SAM3 alone finds nearly every oriel cell but also fires on ordinary bays (\cref{tab:abl_oriel}). A depth check removes most false cells but also a third of the true ones. The cell classifier, which combines SAM3 detections, depth, appearance and the grid, recovers the recall, and the photo gate blanks photos without oriels.



\begin{table}[t]
\centering
\caption{Oriel cell detection results pooled across all floor-by-bay cells. P and R denote precision and recall, respectively.}
\label{tab:abl_oriel}
\small
\begin{tabular}{lcccc}
\toprule
Variant & P & R & F1 & IoU \\
\midrule
SAM3 boxes & 0.120 & \textbf{0.910} & 0.211 & 0.118 \\
+ depth check & 0.696 & 0.649 & 0.672 & 0.506 \\
+ cell classifier & 0.748 & 0.882 & 0.809 & 0.680 \\
+ photo gate (ours) & \textbf{0.834} & 0.867 & \textbf{0.851} & \textbf{0.740} \\
\bottomrule
\end{tabular}
\end{table}

\section{Conclusion, Limitations, and Future Work}
\label{sec:conclusion}

We present \method, which recovers an editable facade program from a single image, combining floor--bay layouts with shared programs for windows, balconies, and oriels. Compared with Astra Light, our method achieves comparable element placement accuracy and more accurate window pane structure recovery at about one-ninth the runtime. The resulting representation enables facade-level and synchronized element editing with substantially fewer code modifications.

Several limitations remain. Our facade layout exploits symmetry and geometric priors, which may be less reliable for irregular facades. Unlike grammar-based approaches, it does not encode recursive rules, potentially making edits to hierarchical repetitions less efficient. At the element level, all oriels within a facade share one design, and new element categories require their own DSLs and inference schemes. Nevertheless, our modular representation allows grammar-based layout inference and additional element categories to be integrated.

Our method assumes frontal or near-frontal views with sufficiently visible elements. Under oblique views, windows on oriel side walls may be misinterpreted as front-facing, while occlusions from balconies, trees, or vehicles may cause elements to be missed. Shutters or blinds may distort element similarity or be mistaken for window subdivisions. Viewpoint-aware modeling, explicit shutter representations, and symmetry-based completion of occluded elements could address these issues. Errors from pretrained segmentation and depth models may also propagate downstream, such as sills being misclassified as railings or projecting balconies being mistaken for Juliet balconies.

Our frontier-model comparison is limited to Astra Light. A preliminary Ultra test on one facade showed a similar editing trend, but broader evaluation is needed.

Future work includes exporting recovered programs to BIM formats such as IFC, extending modeling to whole buildings using multiple views, and incorporating appearance recovery. Our procedural representations could also provide structured targets for frontier models, which may not reliably discover similarly reusable abstractions without explicit guidance.

\section*{LLM Usage Statement}
We used Claude and ChatGPT for writing and editing the manuscript, including figure captions. Claude and Cursor assisted with research code implementation, including evaluation scripts, annotation tools, figure generation scripts, the modeling pipeline, and the compiler, as well as figure revisions and experiment execution. LLM assistance was also used to refine the DSL specification. The resulting compiler is rule-based and does not use an LLM at inference time. Some training images were generated using GPT-6.1 Sol Light. GPT-6 Astra was used as a comparison method. Claude was used to perform code edits in the editability evaluation.
The authors supervised all AI-assisted implementation and experiments, reviewed and revised AI-assisted writing and figures, and take full responsibility for the final content.
All reported results were derived from experimental data using reproducible scripts, and all test labels were provided by human annotators.

{
    \small
    \bibliographystyle{ieeenat_fullname}
    \bibliography{main}
}

\clearpage
\makeatletter
\if@twocolumn
  \onecolumn
\fi
\makeatother
\appendix

\section{Methodological Details}
\label{supp:implementation}

This section expands Secs.~\ref{sec:facade_recovery}--\ref{sec:compilation}.
Sec.~\ref{supp:grammar} shows a complete recovered program as an example of the DSL. 
Sec.~\ref{supp:algorithms} gives the recovery pseudocode with matching detail after each one.
Sec.~\ref{supp:compiler_spec} lists the compiler-side geometric specification, which is applied only after $\mathcal{F}$ is recovered and does not change type programs or layout labels.
As in Sec.~\ref{sec:method}, $\mathcal{F}=(\mathcal{L},\mathcal{P})$ with reusable type programs $\mathcal{P}=\{P_t\}$.
Thresholds were chosen on training photos and a separate validation set of 30 facades wherever possible, and no threshold was adjusted after the final test scores were computed.

\subsection{DSL specification}
\label{supp:grammar}

\begin{figure}[!htbp]
\centering
\begin{minipage}[c]{0.29\linewidth}
\centering
\textbf{(a)}\\[1mm]
\includegraphics[width=\linewidth]{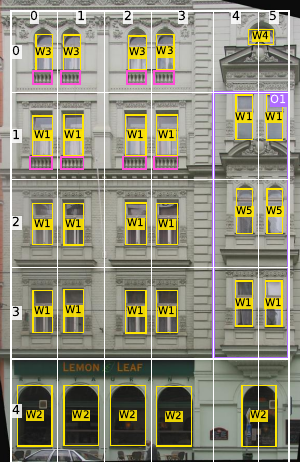}
\end{minipage}\hfill
\begin{minipage}[c]{0.68\linewidth}
\textbf{(b) Layout $\mathcal{L}$}
\footnotesize
\begin{verbatim}
floors      0:2.70  1:2.90  2:2.92  3:3.05  4:3.44
bays        0:1.55  1:1.55  2:1.56  3:2.06  4:1.50  5:1.00
floor_order 0 1 2 3 4
bay_order   0 1 2 3 4 5
placement   0: W3  W3  W3  W3  W4  .
            1: W1  W1  W1  W1  W1  W1
            2: W1  W1  W1  W1  W5  W5
            3: W1  W1  W1  W1  W1  W1
            4: W2  W2  W2  W2  W2  .
balconies   B1 floor 0, bays 0 1 2 3
            B1 floor 1, bays 0 1 2 3
            O1 floor 1, bays 4 5
            O1 floor 2, bays 4 5
            O1 floor 3, bays 4 5
instances   28 photo boxes, e.g. W3 at (0, 0): 190 200 222 269
\end{verbatim}
\end{minipage}

\vspace{1mm}
\begin{minipage}{\linewidth}
\textbf{(c) Element programs $\mathcal{P}$}
\end{minipage}
\begin{minipage}[t]{0.48\linewidth}
\footnotesize
\begin{verbatim}
W1  (16 windows)
  window rectangle(1.0, 1.4)
  panes glass:
    root split(h=0.67) A B
    A grid(1x0)
W2  (5 windows)
  window head_body(width=1.0, body=1.3,
         head=semicircle, head_height=0.4)
  regions:
    glass = inset(root, 0.06*min_side)
    body = body(glass)
    head = head(glass)
  panes glass:
    root grid(0x2)
W3  (4 windows)
  window head_body(width=1.0, body=1.3,
         head=semicircle, head_height=0.4)
  regions as in W2
  panes glass:
    root split(h=0.67) A B
    A grid(1x0)
\end{verbatim}
\end{minipage}\hfill
\begin{minipage}[t]{0.48\linewidth}
\footnotesize
\begin{verbatim}
W4  (1 window)
  window head_body(width=1.0, body=1.3,
         head=semicircle, head_height=0.4)
  regions as in W2
  panes glass:
    root eps
W5  (2 windows)
  window head_body(width=1.0, body=1.3,
         head=semicircle, head_height=0.4)
  regions as in W2
  panes glass:
    root split(h=0.84) A B
B1  (8 balconies)
  balcony rectangle(0.8, 1.5)
  structure juliet
  railing:
    kind open_work
    material masonry
O1  (6 cells)
  balcony rectangle(depth=1.5)
  enclosure enclosed
  walls:
    infill wall
\end{verbatim}
\end{minipage}
\caption{Complete program recovered for the facade of Fig.~\ref{fig:pipeline} of the main paper. Repeated definitions are abbreviated for readability. (a) Photo with the floors (0--4) and bays (0--5) of the program, each window labeled with its type, the B1 balconies (magenta) and the O1 oriel cells (purple). (b) Layout $\mathcal{L}$, field by field. Floors and bays are listed as \texttt{id:size}, where the size is the height of the floor or the width of the bay in meters. A dot marks a bay covered by the opening to its left, and balconies are stored as one record per bay. (c) Element programs $\mathcal{P}$ in the text syntax, with the number of instances of each type. 
Type names W1--W4, B1 and O1 follow Fig.~\ref{fig:pipeline}, which shows a simplified version of this layout with floors numbered from the bottom and the two oriel bays drawn as one. Long lines are wrapped, and the region block shared by the arched types is printed once.
}
\label{fig:supp_dsl}
\end{figure}

Fig.~\ref{fig:supp_dsl} lists the complete program that our pipeline recovers for the facade of Fig.~\ref{fig:pipeline} of the main paper, which shows a simplified version of it. A program $\mathcal{F}=(\mathcal{L},\mathcal{P})$ is stored as one JSON document, and the edits of Sec.~\ref{sec:supp_editing} are counted in this file. The figure shows the layout $\mathcal{L}$ field by field and the element programs $\mathcal{P}$ in the text syntax of Fig.~\ref{fig:catalog}, which a parser turns into the same JSON. Parsing the listed element programs gives back the stored ones.

\subsection{Pseudocode}
\label{supp:algorithms}

Each listing below is followed by the matching recovery detail.
Thresholds used in the listings are collected in Tab.~\ref{tab:supp_params}.

\subsubsection{Full pipeline}
\label{supp:full_pipeline}

Layout recovery runs before element programs so that balconies can ignore oriel cells and so that every instance is placed on the same grid.
Compilation uses the fixed geometric rules of Sec.~\ref{supp:compiler_spec}.

\begin{algorithm}[h]
\caption{Full facade recovery}
\label{alg:full}
\begin{algorithmic}[1]
\Require facade photo $I$
\Statex \textbf{Layout recovery}
\State $(\mathrm{grid}, W) \gets \textsc{SharedLayout}(I)$ \Comment{Alg.~\ref{alg:layout}}
\State $C^{\mathrm{ori}} \gets \textsc{OrielCells}(I,\mathrm{grid})$ \Comment{Alg.~\ref{alg:oriel_cells}}
\Statex \textbf{Element program recovery}
\State $(\ell^{\mathrm{win}}, \{P^{\mathrm{win}}_t\}) \gets \textsc{Windows}(W,\mathrm{grid})$ \Comment{Alg.~\ref{alg:window}}
\State $(\ell^{\mathrm{bal}}, \{P^{\mathrm{bal}}_t\}) \gets \textsc{Balconies}(I,\mathrm{grid},C^{\mathrm{ori}})$ \Comment{Alg.~\ref{alg:balcony}}
\State $P^{\mathrm{ori}} \gets \textsc{Oriels}(C^{\mathrm{ori}})$ \Comment{Alg.~\ref{alg:oriel}}
\Statex \textbf{Compilation}
\State $\mathcal{P} \gets \{P^{\mathrm{win}}_t\}\cup\{P^{\mathrm{bal}}_t\}\cup\{P^{\mathrm{ori}}\}$
\State $\mathcal{L} \gets$ instances on $\mathrm{grid}$ with labels $\ell^{\mathrm{win}},\ell^{\mathrm{bal}}$ and cells $C^{\mathrm{ori}}$ into $\mathcal{P}$
\State $\mathcal{M} \gets$ Blender model of $\mathcal{F}=(\mathcal{L},\mathcal{P})$ with type-wide $w,h$, sill/floor, bay center
\Ensure $\mathcal{F}$, $\mathcal{M}$
\end{algorithmic}
\end{algorithm}

\subsubsection{Layout recovery}
\label{supp:layout_recovery}

\paragraph{Shared floor--bay grid.}
Windows anchor the floors and bays.
SAM3~\cite{carion2026sam3} proposals above $\tau_{\mathrm{a}}$ are kept as anchors.
Lower-scoring boxes in $[\tau_{\mathrm{f}},\tau_{\mathrm{a}})$ fill gaps only when they barely overlap the anchors.
Near-duplicates are merged by containment or IoU.

\begin{algorithm}[h]
\caption{Shared facade layout}
\label{alg:layout}
\begin{algorithmic}[1]
\Require facade photo $I$
\State $W \gets \mathrm{SAM3}(I,\texttt{window})$
\State keep boxes with score $\ge\tau_{\mathrm{a}}$
\State add score $\in[\tau_{\mathrm{f}},\tau_{\mathrm{a}})$ if overlap with every kept box $<\rho$
\State merge pairs with containment $\ge\kappa$ or IoU $\ge\iota$
\State drop boxes on excluded-object masks
\State $\mathrm{grid} \gets$ floor bands and bay lines from $W$
\State scale so mean story height $=\bar{h}$
\Ensure $\mathrm{grid}$, $W$
\end{algorithmic}
\end{algorithm}

\paragraph{Detection.}
Each SAM3 window mask is converted to a box and intersected with the detector box to limit mask spillover.
Windows shorter than $13\,\mathrm{px}$ on a side are dropped.
Boxes covered at least halfway by a vehicle mask (\texttt{car}, \texttt{truck}, \texttt{van}, score $\ge 0.5$) are removed.
The intersection limits expansion beyond the detector box. It does not by itself shrink an oversized detector box.
Windows on side facades at the image edges, such as a neighboring building or a side wall, are dropped as well.

\paragraph{Floor--bay grid.}
Window rows define floor bands.
Horizontal gaps between neighboring windows on a floor define intervals in which a bay boundary may lie.
When gap intervals from different floors overlap, their common interval defines a shared boundary at its center.
Each floor also adopts boundaries from other floors when they do not cut its windows.
Multi-column openings are stored as spans on the shared column grid, and sizes are scaled so that the mean story height is $\bar{h}$.

\paragraph{Locating occupied oriel cells.} A photo-level gate blanks facades without oriels when its score is below 0.70. Otherwise the cell classifier of Sec.~\ref{supp:oriel_cell_model} scores each floor--bay cell. Cells with score at least 0.5 are decoded into one floor interval shared by a set of bays, with mirror bays taken jointly when facade symmetry is strong, and adjacent bays of the set form one block. Four refinement rules then edit the blocks: (1) drop a top floor band shorter than 85\% of the median story height, (2) on asymmetric facades, drop top-floor cells with probability below 0.05, (3) add a candidate cell supported jointly by depth, SAM3 cover and occupancy probability, and (4) extend occupancy one floor upward when depth is consistent with the cell below. Open balconies covered at least halfway by the recovered cells are removed before Alg.~\ref{alg:balcony}.



\begin{algorithm}[t]
\caption{Oriel cell detection}
\label{alg:oriel_cells}
\begin{algorithmic}[1]
\Require $I$, $\mathrm{grid}$
\If{photo-level gate says no oriel}
\State \Return $\emptyset$
\EndIf
\State score each floor--bay cell with SAM3, depth, appearance and $\mathrm{grid}$
\State $C \gets$ contiguous blocks decoded from the scores
\State enforce reflection symmetry on $C$
\State refine $C$ with depth and SAM3 oriel masks
\Ensure occupied cells $C$
\end{algorithmic}
\end{algorithm}


\subsubsection{Element program recovery}
\label{supp:element_recovery}



\paragraph{Typing windows and pane programs.} Box geometry gives an initial GMM grouping. A fold gate links floor-mirror and same-bay partners and splits mixed pane structures. A joint vote over these partners and a local refinement with Eq.~\eqref{eq:window_assignment} then reassign types. Each type keeps the pane arrangement shared by the largest group of its members. Members of this winning group differ only in their cut positions, which are copied from the medoid member if it belongs to the winning group, and otherwise from another member of the winning group.

\begin{algorithm}[t]
\caption{Windows: group and recover programs}
\label{alg:window}
\begin{algorithmic}[1]
\Require $W$, $\mathrm{grid}$
\State $\{G_k\} \gets$ GMM clusters of $W$ on normalized $(w,h,w/h)$
\State fold-gate must-links for floor mirrors and same-bay partners, then structure-split on cosine$(f_i)$
\State joint vote over mirror and same-bay partners, then local refinement: $\ell_i \gets \arg\min_t C_i(t)$ with $C_i$ as in Eq.~\eqref{eq:window_assignment}
\State for each type $t$: $P_t \gets$ majority pane program among $\{i : \ell_i = t\}$, with cut positions from the medoid when it is in the winning group
\Ensure type labels $\ell$ and programs $\{P_t\}$
\end{algorithmic}
\end{algorithm}

\begin{figure*}[t]
\centering
\includegraphics[width=\linewidth]{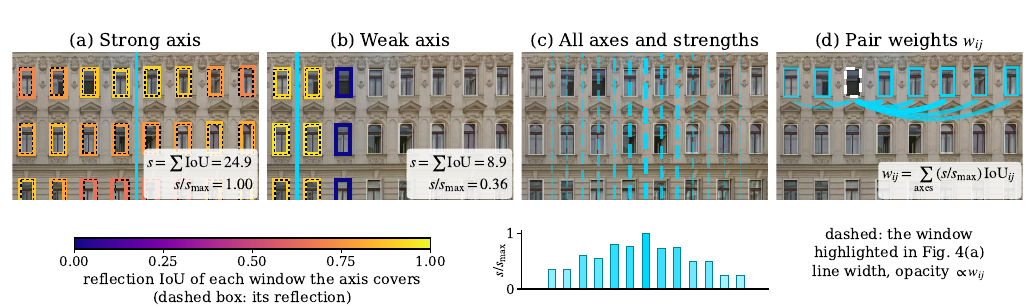}
\caption{Local mirror axes and pair weights on the facade of Fig.~\ref{fig:prior}(a). (a, b) For each axis, every window is reflected (dashed) and matched to the window it overlaps most. The extent grows outward while at least 75\% of the windows inside it find a match, and the strength $s$ sums the best reflection IoUs of the windows in the extent, including those below the crop. A window in the extent whose reflection falls off the facade counts zero (purple in b). (c) All axes, with opacity and bar height giving $s/s_{\max}$. (d) Pair weights $w_{ij}$ of the window highlighted in Fig.~\ref{fig:prior}(a), summed over the axes that pair it with each partner.}
\label{fig:supp_symmetry}
\end{figure*}

\paragraph{Grouping.} Initial groups use a diagonal-covariance GMM on the per-facade z-scored features $(w/W, h/H, (w/W)/(h/H))$, with the number of components chosen by silhouette. The fold gate adds must-links between floor-mirror pairs (IoU at least 0.3 after reflection) and between size-compatible partners in the same bay on adjacent floors (height and width within a factor 1.3). Average-linkage clustering on the pane-tree head probabilities $f_i$ then splits groups that mix structures, without cutting those must-links. A joint vote next moves each window to the type best supported by its partners, its mirror partners on the same floor and its same-bay neighbors on adjacent floors, each counted by how well the two boxes overlap. The overlap is occlusion-aware, so a hidden top or bottom is a lower bound and a SAM3 \texttt{shutter} strip along a side leaves the width open. Local refinement then minimizes Eq.~\eqref{eq:window_assignment}, with weights $w_{ij}$ from local mirror axes that each hold over part of the facade (Fig.~\ref{fig:supp_symmetry}). It catches symmetric groups that the floor-wide axes miss, such as a group of bays away from the facade center. Windows at least 50\% covered by an occluder sit out of this refinement and keep their earlier labels. Once the floor--bay grid is built, a window that would overlap a neighbor or stick out of its cell at its type's size moves to the closest other type with the same structure that fits, or else becomes a type of its own.

\paragraph{Programs.} Arrangements are compared through a discrete fingerprint of the window program that ignores cut positions. A tie between equally large groups goes to the medoid's arrangement. The medoid is the member whose DINOv2 appearance features are most similar on average to those of the other members, so its own predicted arrangement can differ from the majority. Multi-child splits are rewritten as nested binary splits so that the compiler can instantiate them.

\paragraph{Filtering and attributing balconies.}
SAM3 balcony boxes are filtered by score, side walls and oriel cells, split when one box covers the Juliet balustrades of several windows, and placed on the grid.
Appearance clustering with DINOv2 is followed by a repetition prior.
Plan, kind and material come from the classifier.
Structure uses depth protrusion.

\begin{algorithm}[t]
\caption{Balconies: filter, group and attributes}
\label{alg:balcony}
\begin{algorithmic}[1]
\Require $I$, $\mathrm{grid}$, oriel cells $C^{\mathrm{ori}}$
\State $B \gets \mathrm{SAM3}(I,\texttt{balcony})$ with score $\ge\tau_{\mathrm{b}}$
\State drop side-wall boxes and boxes on $C^{\mathrm{ori}}$
\State split multi-window Juliet boxes per window and place on $\mathrm{grid}$
\State cluster $B$ by mean-pooled DINOv2
\State link repeats on the same floor or stacked in one bay
\State predict plan, kind and material
\State structure $\gets$ projecting if depth protrusion $>d$, else Juliet
\State for each type $t$: $P_t \gets$ average attribute probabilities among $\{i:\ell_i=t\}$, with rooftop from layout
\Ensure type labels $\ell$ and programs $\{P_t\}$
\end{algorithmic}
\end{algorithm}

SAM3 uses the prompt \texttt{balcony} with score at least $\tau_{\mathrm{b}}$ and side length at least $16\,\mathrm{px}$.
Side-wall boxes and boxes that fall on the cells $C^{\mathrm{ori}}$ from Alg.~\ref{alg:oriel_cells} are dropped.
A Juliet balustrade box below two or more windows is split at vertical gaps of at least 0.8 window heights.
Each box is assigned to its floor band and to every bay that covers at least $15\%$ of its width, then centered under the overlapping windows of that floor.
Types are formed by DINOv2 appearance clustering with repetition must-links along floors and stacked bays.
Units whose widths differ by a factor of two or more never share a type.
Plan, kind and material use mean class probabilities within a type.
Material applies only to open-work railings.
Projecting versus Juliet uses metric depth protrusion greater than $d$, not the classifier structure head.
A top-floor unit with no window above it in its bays is marked rooftop and keeps the group's other attributes.

\paragraph{Shared oriel plan and skin.}
All oriel cells of a facade share one program.
Circular plan and curtain-wall skin each require a strict majority over cells.
Otherwise the defaults are rectangular and punched.
How punched and curtain skins are built in 3D is a compiler rule (Sec.~\ref{supp:compiler_spec}).

\begin{algorithm}[t]
\caption{Oriels: plan and skin}
\label{alg:oriel}
\begin{algorithmic}[1]
\Require oriel cells $C$
\If{$C=\emptyset$}
\State \Return $\emptyset$
\EndIf
\State plan $\gets$ circular if a strict majority of cells vote circular, else rectangular
\State skin $\gets$ curtain wall if a strict majority of cells vote curtain, else punched
\State $P \gets$ (plan, skin)
\Ensure program $P$
\end{algorithmic}
\end{algorithm}

Plan comes from the balcony classifier on each recovered cell.
Skin comes from the dedicated oriel skin model.

\paragraph{Thresholds and metric defaults.}
Tab.~\ref{tab:supp_params} lists the main thresholds and metric constants used in the algorithms above.

\begin{table}[t]
\centering
\caption{Default constants (released code).}
\label{tab:supp_params}
\small
\begin{tabular}{llc}
\toprule
Symbol & Meaning & Default \\
\midrule
$\alpha$ & weight of the structure distance in Eq.~(1) & 4 \\
$\tau_{\mathrm{a}}$, $\tau_{\mathrm{f}}$, $\rho$ & window anchor / fill / max fill overlap & $0.7$, $0.5$, $0.2$ \\
$\kappa$, $\iota$ & merge containment / IoU & $0.55$, $0.25$ \\
$\bar{h}$ & mean story height & $3\,\mathrm{m}$ \\
$\tau_{\mathrm{b}}$ & balcony SAM3 score & $0.45$ \\
$d$ & projecting if depth protrusion $>d$ & $0.10\,\mathrm{m}$ \\
\bottomrule
\end{tabular}
\end{table}

\subsection{Compiler specification}
\label{supp:compiler_spec}

This subsection implements the compilation block of Alg.~\ref{alg:full}.
The compiler turns a recovered $\mathcal{F}$ into Blender geometry with fixed construction rules.
It does not re-estimate layout labels or type programs, and it does not run an LLM or a photometric objective at inference time.
An LLM was used only while writing the compiler code.

\begin{table}[t]
\centering
\caption{Compiler geometric defaults (meters).}
\label{tab:supp_compiler}
\small
\begin{tabular}{lc}
\toprule
Quantity & Default \\
\midrule
Window recess behind the wall face & $0.11$ \\
Window recess in an oriel front & $0.01$ \\
Projecting balcony / oriel slab depth & $1.5$ \\
Projecting railing height & $1.1$ \\
Masonry Juliet railing in front of the wall & $0.15$ \\
Enclosed oriel wall thickness & $0.20$ \\
\bottomrule
\end{tabular}
\end{table}


\paragraph{Window openings and frames.} Instances of one type receive the type median width and height. Windows of one bay share a common center line at the median of their centers, and bottoms on the same floor and type are aligned to a median sill. The compiler cuts wall openings and builds frames, glazing and bars from the pane program already chosen in Alg.~\ref{alg:window}.

\paragraph{Balcony slabs and railings.}
A projecting balcony is a slab of depth $1.5\,\mathrm{m}$ with railings of height $1.1\,\mathrm{m}$ on the exposed edges.
A Juliet balcony has no slab, and its railing is cut to the windows it covers. Metal railings sit inside the opening, solid and panel railings sit flush with the wall, and masonry balustrades stand 0.15 m in front of it.
A rooftop balcony places railings on the roof surface of its story.
Open-balcony width follows the bay span assigned in Alg.~\ref{alg:balcony}.

\paragraph{Oriel volumes and skins.}
Stacked oriel cells share intermediate slabs.
Only the topmost volume receives a separate roof.
For a punched skin, a covered window moves to the front panel when at least $60\%$ of its width fits in that panel.
Otherwise it stays on the original wall.
For a curtain-wall skin, covered windows are replaced by glazing with a transom $2.1\,\mathrm{m}$ above each slab.
Adjacent circular curtain-wall cells merge into one semicircular volume.
An open balcony that overlaps an oriel cell on the same floor is omitted, while a railing above the topmost volume may remain as a roof terrace.

\paragraph{Doors.} Doors are detected and placed only so that the model is complete, while they are not among the element classes in our pipeline. SAM3 finds them with the prompt \texttt{door}, and they are grouped into types by their box geometry and placed on the grid as plain rectangles. The compiler cuts the opening, which reaches down to the ground on the ground floor, and fills it with a frame, a wooden panel and a threshold. Doors are not labeled in the test set and are not evaluated.

\section{Models and Training}
\label{sec:supp_models}
\label{supp:impl}

This section gives the learned models used by Algs.~\ref{alg:oriel_cells}--\ref{alg:oriel}.
Tab.~\ref{tab:supp_train} summarizes the training data.
Sec.~\ref{supp:win_model} is the window pane-tree predictor.
Sec.~\ref{supp:bal_model} is the balcony attribute classifier.
Sec.~\ref{supp:oriel_cell_model} is the oriel cell detector.
Sec.~\ref{supp:oriel_skin_model} is the oriel skin classifier.
No test facade is used to train or tune any of these models.
At test time, SAM3~\cite{carion2026sam3} detects windows and balconies and Depth Anything~3 provides depth.

\begin{table}[t]
\centering
\caption{Training data for each learned model. No test facade appears in any row.}
\label{tab:supp_train}
\small
\setlength{\tabcolsep}{3pt}
\begin{tabular}{lll}
\toprule
Model & Source & Scale \\
\midrule
Pane-tree predictor & Synthetic grammar renders & 26{,}439 train / 2{,}305 val images (5{,}291 / 461 layouts) \\
 & Hand-labeled CMP crops & 86 crops from 50 facades ($\times 8$) \\
 & SDXL + ControlNet + IP-Adapter & 99 images ($\times 8$) \\
\midrule
Balcony classifier & CMP + LSAA balcony crops & 1{,}440 train / 181 val crops \\
  & GPT-6.1 Sol Light & 30 curved-front crops from 28 images \\
\midrule
Oriel cell detector & Hand-labeled floor--bay cells & 454 photos (19{,}353 cells, 1{,}268 positive) \\
Oriel skin classifier & Skin-labeled oriel photos & 120 photos (21 curtain, 99 punched) \\
\bottomrule
\end{tabular}
\end{table}

\subsection{Window pane-tree predictor}
\label{supp:win_model}

\paragraph{Training data.}
We train primarily on synthetic windows sampled from our window DSL.
The synthetic set contains 5{,}752 window layouts, each rendered about five times with randomized appearance and reveal depth. The 5{,}291 training layouts give 26{,}439 images and the 461 validation layouts give 2{,}305 images. 
No layout is shared between the two splits.
Layouts are balanced across structure tiers: plain glass, mullions only, transoms only, whole-glass grids, two-part splits, and multi-level splits.
To narrow the domain gap, we add 86 hand-labeled window crops from 50 CMP facades~\cite{tylecek2013cmp}, disjoint from our test facades, and 99 photo-like windows generated by SDXL~\cite{podell2024sdxl} with a Canny ControlNet~\cite{zhang2023controlnet} conditioned on our synthetic renders and an IP-Adapter~\cite{ye2023ipadapter} conditioned on real window references, so that each generated image inherits the pane structure of its synthetic source.
Both real and photo-like sets are oversampled eight times.

Each window program is converted into per-node supervision in image coordinates: a prefix class for everything outside the pane tree (frame shape, regions and program, 8 classes), the box of the pane region $b_{\mathrm{root}}$, and, for every node, its box, its type (single pane, grid, or split), the numbers of vertical and horizontal bars $(V,H)\in\{0,\dots,16\}^2$ of a grid, and, for a split, its axis and cut positions as fractions of the node's extent.
We keep only samples whose per-node labels convert back to exactly the original program.

\paragraph{Model and loss.}
A DINOv2 ViT-S/14 encoder~\cite{oquab2023dinov2} produces a feature map from a $336\times 336$ input.
A global head predicts the prefix class and $b_{\mathrm{root}}$.
For each node, an $8\times 8$ RoIAlign~\cite{he2017maskrcnn} feature of the node's box is combined with a box embedding and the global feature.
A node head predicts the type, the bar counts, the split axis and, for splits, a 16-bin cut profile along each axis with, per bin, the probability that it contains a cut and the cut's offset within the bin.
During training, nodes use their ground-truth boxes, perturbed by Gaussian noise of 3\% of the box size.
The loss is
\begin{equation}
\mathcal{L} = \mathcal{L}_{\mathrm{pre}} + 5\,\bigl\lVert \hat{b}_{\mathrm{root}} - b_{\mathrm{root}} \bigr\rVert_1
+ \sum_{n} \Bigl[ \mathcal{L}^{n}_{\mathrm{type}}
+ \mathbf{1}^{n}_{\mathrm{grid}} \bigl( \mathcal{L}^{n}_{V} + \mathcal{L}^{n}_{H} \bigr)
+ \mathbf{1}^{n}_{\mathrm{split}} \bigl( \mathcal{L}^{n}_{\mathrm{axis}} + 2\,\mathcal{L}^{n}_{\mathrm{pres}}
+ \mathcal{L}^{n}_{\mathrm{off}} \bigr) \Bigr],
\label{eq:structure_loss}
\end{equation}
where $\mathcal{L}_{\mathrm{pre}}$, $\mathcal{L}_{\mathrm{type}}$, $\mathcal{L}_{V}$, $\mathcal{L}_{H}$ and $\mathcal{L}_{\mathrm{axis}}$ are cross-entropy losses, $\mathcal{L}_{\mathrm{pres}}$ is a binary cross-entropy over the bins of the ground-truth axis with a positive weight of 4, and $\mathcal{L}_{\mathrm{off}}$ is an $\ell_1$ loss on the offsets of bins that contain a cut.
The number of children is not supervised directly. It equals the number of predicted cuts plus one.

\paragraph{Training.}
We train in two stages with AdamW (weight decay $10^{-4}$), batch size 16, a cosine learning-rate schedule and gradient clipping at 1.0.
The first stage trains the heads for 8 epochs with the backbone frozen and a learning rate of $10^{-4}$.
The second stage fine-tunes the whole network for 10 epochs with learning rates of $10^{-5}$ for the backbone and $10^{-4}$ for the heads.
We augment 85\% of the samples with photometric degradation (color jitter, grayscale conversion, down- and up-sampling, blur, noise and JPEG compression) and, with probability 0.6, re-crop the window tightly with random padding and place it on a neutral background at the scale used at inference.
Otherwise we take a random context crop that contains the whole glass.
Horizontal flips (probability 0.5) mirror the image and its tree labels.
After each epoch we decode the validation set and keep the checkpoint with the highest exact-match accuracy.

\paragraph{Inference.}
At test time the tree is decoded top-down.
The model predicts the prefix and $b_{\mathrm{root}}$ and classifies the root node.
For a split, cuts are read from the profile as bins with presence probability above 0.5, merging cuts closer than 0.04 and keeping at most 7.
The cuts define the child boxes, which are decoded recursively up to depth 5 and 64 nodes.
The resulting tree is converted back to a window program.
The structural descriptors $f_i$ used for grouping are taken from this predictor.

\subsection{Balcony attribute classifier}
\label{supp:bal_model}

The balcony classifier predicts plan shape, railing kind, material and a structure from a crop of each open balcony.
A frozen DINOv2 ViT-S/14 backbone feeds linear heads.
We train on labeled balcony crops from CMP and LSAA, excluding all test facades, and supplement them with 30 crops from 28 balcony images generated using GPT-6.1 Sol Light from text prompts describing rectangular and curved balconies. These additional examples address the underrepresentation of balconies with curved edges but approximately rectangular floor plans, which are labeled as rectangular in our classification scheme.
Training uses Adam for 20 epochs on $224 \times 224$ crops, updating only the heads. At inference, plan, kind and material come from this classifier. Its structure head is not used for the final projecting / Juliet decision, which uses metric depth protrusion (Alg.~\ref{alg:balcony}). Its skin head for oriels is not used either, since it never predicts a curtain wall (Sec.~D.3). Per-type attributes average the members' class probabilities.


\subsection{Oriel cell detector}
\label{supp:oriel_cell_model}

Each floor--bay cell is described by monocular depth features from Depth Anything 3~\cite{depthanything3}, SAM3 scores for the prompts \emph{enclosed balcony}, \emph{closed balcony}, \emph{glazed balcony}, \emph{oriel window} and \emph{bay window}, its layout and reflection position, and a DINOv2 embedding of the cell crop enlarged by 25\% on each side for context, reduced to 16 dimensions by PCA. 
A HistGradientBoosting photo gate and a per-cell classifier are trained on 454 facades with hand-labeled oriel cells. No test facade is included.
Their scores are decoded into oriel blocks as described in Sec.~\ref{supp:algorithms}.


\subsection{Oriel skin classifier}
\label{supp:oriel_skin_model}

Skin (punched windows vs.\ curtain wall) is predicted by logistic regression on per-cell DINOv2 features.
We train on 120 skin-labeled oriel photos (21 curtain wall, 99 punched), choosing the regularization by grouped cross-validation over photos.
At inference, each predicted oriel cell receives a skin score and the facade takes a majority vote over its cells.
Plan shape for oriel cells comes from the balcony classifier's plan head on the same crops.

\section{Experimental Setup Details}
\label{sec:supp_setup}
\label{sec:supp_metrics}

This section gives the evaluation setup behind the main tables.
Sec.~\ref{supp:testset} describes the 100-photo test set and labels.
Learned models and their training are in Sec.~\ref{sec:supp_models}.
Sec.~\ref{supp:baselines} states how \citet{hu2022} and Astra are compared.
Sec.~\ref{supp:metrics} defines the element-level metrics. Layout F1 is detailed in Sec.~\ref{sec:supp_layout}.

\subsection{Test set}
\label{supp:testset}
The 100 test photos show buildings in European and North American cities, 19 from CMP~\cite{tylecek2013cmp} (17 base and 2 extended) and 81 from LSAA~\cite{lsaa}. No photo of a test building was used to train or tune any part of the pipeline.
For windows, we grouped the usable SAM3 window proposals of each facade into types by hand and labeled one shape and pane structure per type. Shop windows and the slit-like windows on cropped side facades or on the side walls of oriels are marked unusable and are not grouped into types. For balconies, one set of labels gives their placement and another their attributes. For placement, we boxed each open balcony by hand (690 boxes). For attributes, we labeled railing kind, material, floor plan and structure (projecting or Juliet) on the 642 balcony crops detected by our pipeline, and these labels serve as the attribute ground truth for all methods. For oriels, we labeled the occupied floor-by-bay cells of 31 photos (279 cells) with their plan and skin. For the layout comparison, we added the windows that SAM3 missed and boxed all balconies again by hand, one box per balcony and floor, starting from the balconies of our output.



\subsection{Baselines}
\label{supp:baselines}
For \citet{hu2022}, we use the authors' released code and semi-supervised checkpoints without retraining. Their model assigns each window crop one of nine structure classes with its parameters, which we translate into our pane-tree format. It handles single windows, so we give it our detections and types and take the most common class of each type, with the mean parameters. All nine classes are rectangular, so its shape score reflects the missing arched class and not the detections.

For Astra, each request contains the facade photo with the prompt \textit{``Forget everything we have discussed. Make this facade image into a parametric 3D Blender model''} (capitalization edited).
We label its outputs on all 100 facades with the same protocol as our test set, treating visually identical windows as types.

\paragraph{Choice of the Astra variant.} We compare against GPT-6 Astra Light mainly. Light is the fastest and cheapest variant of the model, and it is the one we could run, label, and score at this scale. The Ultra variant produces more detailed geometry but took $846 \pm 171$\,s per facade on the five facades we tried, about five times as long as Light, which kept us from running it at scale. We report an editing trial with Ultra in Sec.~\ref{sec:supp_edit_dsl} and leave a full evaluation of Ultra and of other frontier models to future work.


\subsection{Metrics}
\label{supp:metrics}
Layout F1 aligns each rendering with the photo floor by floor and bay by bay and compares windows and balconies cell by cell and oriels as whole elements (Sec.~\ref{sec:supp_layout}). Layout F1 detects windows with SAM3 on a rendering from the photo's viewpoint and reads balconies and oriels from each 3D model, since their rendered appearance depends strongly on shading. Astra often does not model balconies as named elements but builds them together with other parts such as sills, 
so its balconies are the parts whose names match the keyword set that scores best for Astra (Sec.~\ref{supp:bal_3d}).
Pane structure is scored by exact match and by
\begin{equation}
\mathrm{TED} = \frac{1}{N} \sum_{i=1}^{N} \max\!\left(0,\; 1 - \frac{d(T_i, \hat{T}_i)}{\max(|T_i|, |\hat{T}_i|)}\right),
\label{eq:ted}
\end{equation}
where $T_i$ and $\hat{T}_i$ are the labeled and predicted pane trees of window $i$, $|T|$ is the number of nodes, $d$ is the tree edit distance~\cite{zhangshasha} with unit costs, and $N$ is the number of labeled windows. Unmatched windows score zero. 

Balconies are matched at IoU $\geq 0.5$, with material counted only on open-work railings and floor plan only on projecting balconies. Balcony attributes are compared on the 487 labeled balconies that both methods model. A balcony that one method did not produce is left out for both, so attribute scores measure how each method reads a balcony, not whether it finds it. Finding balconies is measured by the layout F1 (Sec. \ref{sec:results_facade}). 

Oriel cells are scored by F1 pooled over all cells. 
Oriel plan and skin are scored per facade as macro F1, on the 24 facades where the labels, Astra and our output all have an oriel. Grouping is scored on pairs of matched elements of the same facade, pooled over facades. A pair is grouped when both elements share a predicted type, and correct when both carry the same labeled type. Pair precision is the share of grouped pairs that are correct, and pair recall the share of same-type pairs that are grouped. For balconies, two balconies carry the same labeled type when all four attributes agree.
Windows are matched one-to-one to the labels at IoU $\geq 0.1$, shape is the macro F1 over rectangular and arched windows, and each window is scored with the structure of its predicted type, so grouping mistakes also cost structure points.

Since our test set is limited in size, we check how much each comparison depends on the choice of test facades with a paired bootstrap. 
We resample the 100 facades with replacement 10,000 times and score each method on each resample. A lead is considered robust when the best method stays ahead of the second best in at least 97.5\% of the resamples. Our leads in window layout, TED, and exact match pass this test, and are marked $\dagger$ in Tab.~\ref{tab:main}, against \citet{hu2022} for TED and exact match and against Astra otherwise. Our pipeline is also faster than Astra on every facade (Sec.~\ref{sec:supp_runtime}).
Astra's lead in balcony material also passes, narrowly. For the other columns, the test set is too small to rank the two methods with confidence.

\begin{table}[t]
\centering
\caption{Paired bootstrap over the test facades (10,000 resamples) for the comparisons of the main table. Bold marks the best value and underline the second best. $\Delta$ is the difference between these two, taken as ours minus the other method, with its 95\% interval. }
\label{tab:supp_bootstrap}
\small
\begin{tabular}{lcccc}
\toprule
Metric & Ours & Astra & Hu et al. & $\Delta$ [95\% interval] \\
\midrule
Window layout F1 & \textbf{0.953} & \underline{0.920} & -- & $+0.032$ [$+0.010$, $+0.053$] \\
Balcony layout F1 & \underline{0.835} & \textbf{0.836} & -- & $-0.001$ [$-0.062$, $+0.061$] \\
Oriel layout F1 & \underline{0.817} & \textbf{0.844} & -- & $-0.027$ [$-0.152$, $+0.084$] \\
\midrule
Window shape & \underline{0.861} & \textbf{0.873} & 0.475 & $-0.012$ [$-0.091$, $+0.059$] \\
Window TED & \textbf{0.780} & 0.610 & \underline{0.695} & $+0.085$ [$+0.049$, $+0.122$] \\
Window exact match & \textbf{0.620} & 0.328 & \underline{0.454} & $+0.165$ [$+0.108$, $+0.227$] \\
\midrule
Balcony railing kind & \underline{0.838} & \textbf{0.863} & -- & $-0.025$ [$-0.167$, $+0.117$] \\
Balcony material & \underline{0.887} & \textbf{0.974} & -- & $-0.087$ [$-0.236$, $-0.001$] \\
Balcony floor plan & \textbf{0.920} & \underline{0.905} & -- & $+0.015$ [$-0.140$, $+0.132$] \\
Balcony structure & \underline{0.812} & \textbf{0.848} & -- & $-0.036$ [$-0.127$, $+0.058$] \\
\midrule
Oriel plan & \textbf{0.842} & \underline{0.749} & -- & $+0.093$ [$-0.228$, $+0.447$] \\
Oriel skin & \textbf{0.822} & \underline{0.743} & -- & $+0.079$ [$-0.140$, $+0.298$] \\
\bottomrule
\end{tabular}
\end{table}

\section{Additional Ablations}
\label{sec:supp_ablation}

As in the main ablation, these results cover all 100 test photos.
Sec.~\ref{supp:bal_consistency} measures how often identical balconies receive identical attributes under the type vote.
Sec.~\ref{supp:bal_det} ablates the rules applied to the balcony detections, and Sec.~\ref{supp:attr_sources} the attribute sources for balconies and oriels.

\subsection{Balcony consistency}
\label{supp:bal_consistency}
Sharing one definition per balcony type also makes the output consistent. Pairs of balconies on a facade with identical labels receive identical attributes in 94.0\% of cases with the type vote, against 59.3\% when each balcony is predicted on its own, and correcting the output to the labels takes 71 edits instead of 185. On types that group only identically labeled balconies, the vote raises attribute accuracy from 0.855 to 0.883.

\subsection{Balcony detection}
\label{supp:bal_det}
Table~\ref{tab:abl_balcony} removes the rules applied to the SAM3 balcony boxes one at a time. Each rule raises F1. The side-wall rule and the removal of balconies on oriel cells trade a little recall for a large drop in false positives. The Juliet split separates railings that SAM3 detects as one box and raises recall without losing precision.


\begin{table}[t]
\centering
\caption{Open-balcony detection, one-to-one matching at IoU $\ge 0.5$ (F1 also at IoU $\ge 0.3$).}
\label{tab:abl_balcony}
\small
\begin{tabular}{lcccc}
\toprule
Variant & Precision & Recall & F1 & F1$_{0.3}$ \\
\midrule
w/o side-wall rule & 0.836 & 0.872 & 0.854 & 0.873 \\
w/o Juliet split & \textbf{0.889} & 0.825 & 0.856 & 0.873 \\
w/o oriel removal & 0.836 & \textbf{0.896} & 0.865 & 0.885 \\
Full (ours) & \textbf{0.889} & 0.859 & \textbf{0.874} & \textbf{0.894} \\
\bottomrule
\end{tabular}
\end{table}

\subsection{Attribute sources}
\label{supp:attr_sources}
Table~\ref{tab:abl_attr} compares alternatives for three attribute decisions. Deciding whether a balcony projects from metric depth, by testing whether its box stands more than 0.10\,m proud of the wall beside it, scores higher than the structure head of the balcony classifier, and it needs no structure training labels, only a threshold set on the validation facades. Averaging the members' class probabilities within a type is better than a majority vote over their top labels. 
A dedicated oriel skin model scores far higher than the balcony classifier's skin head, which never predicts a curtain wall.

\begin{table}[t]
\centering
 \caption{Attribute sources, macro F1. For the type vote, the mean of the macro F1 over railing kind, material, floor plan and structure. As in Tab.~\ref{tab:abl_grouping}, balcony rows are computed over all balconies modeled by our method, including those not modeled by Astra. Oriel skin is scored per facade on the 24 test facades of Tab.~\ref{tab:main}, where the labels, Astra and our output all have an oriel.}
\label{tab:abl_attr}
\small
\begin{tabular}{lc}
\toprule
Balcony structure & Macro F1 \\
\midrule
Balcony classifier & 0.811 \\
Depth protrusion $> 0.10$\,m (ours) & \textbf{0.829} \\
\midrule
Type vote & Mean macro F1 \\
\midrule
Majority of top labels & 0.862 \\
Mean of probabilities (ours) & \textbf{0.868} \\
\midrule
Oriel skin & Macro F1 \\
\midrule
Skin head of the balcony classifier & 0.368 \\
Oriel skin model (ours) & \textbf{0.822} \\
\bottomrule
\end{tabular}
\end{table}

\section{Editing Comparison}
\label{sec:supp_editing}

\subsection{Experimental protocol}
\label{sec:supp_edit_protocol}


This section states the editability protocol behind Tab.~\ref{tab:edit}. On each of ten test facades we make five kinds of edits in three variants each, and average the three per facade. 
A floor is added at the top, in the middle, or at the bottom, and a bay at the left, in the middle, or at the right. 
The new floor or bay copies its neighbor with its windows, balconies, and oriel. For windows and balconies, the target is the most frequent type that our pipeline recovers for the facade, and all its instances change. For window-type edits, we select three patterns from five randomly generated valid candidates after rendering, excluding architecturally implausible configurations. For balcony-type edits, we randomly select three valid combinations of structure, floor shape, and railing. An oriel is changed into the three other combinations of plan and skin. Type edits are made only on the facades that have such elements in every method, which leaves 7 facades for balconies and 5 for oriels. With all five window candidates, the counts are 169.1 words for Astra and 19.5 for ours.

All edits are performed by the same LLM coding assistant (Claude). For each method, Claude receives the generated output (a Blender script for Astra or a recovered procedural program for our method) and a test plan specifying the edits and their variants for each facade. It is instructed to make as few modifications as possible to achieve the intended result. All edited outputs are successfully executed in Blender without errors. The word counts are then computed from the original and edited files by a deterministic script. A word is an \emph{identifier}, a \emph{keyword}, a \emph{number}, or a \emph{word inside a string}, and the count is the word-level edit distance between the two files.
The identified edits are not guaranteed to be globally minimal, as would also be the case with human editors, but the same editing tasks, instructions, and LLM coding assistant are applied to every method, so the evaluation protocol is consistent across them.
For Astra + our DSL (Sec.~\ref{sec:supp_edit_dsl}), Astra does not receive our compiler, so its model is built by its own builder script, and edits to that script are counted.


\subsection{Comparison with Astra+DSL}
\label{sec:supp_edit_dsl}

Giving Astra our DSL as a reference does not close the gap, as shown in \cref{tab:edit_dsl}. In this setting, Astra receives the photo together with the description of our grammar and example programs, and the prompt \textit{``Forget everything we have discussed. Make this facade image into a parametric 3D Blender model, written in the attached DSL and compiled from it''} (capitalization edited). Astra adopts the hierarchy of the DSL but optimizes for reproducing the photo, so it does not choose on its own the abstractions that make later edits cheap, such as references through ordered lists. Adding a floor is one identifier in our ordered floor list, whereas Astra rewrites the whole row and its positional references.


We extended the preliminary Astra Ultra evaluation mentioned in Sec.~\ref{sec:conclusion} of the main paper from one to five test facades, evaluating both with and without our DSL (\cref{tab:supp_ultra}). On these five facades, providing our DSL increases the cost of floor and bay edits and reduces the cost of window and balcony edits, for both Light and Ultra. Ultra needs more words than Light for floor and bay edits, with or without our DSL. These results suggest that improved model capability does not necessarily translate into better editability, highlighting the benefits of our approach, which explicitly structures architectural elements through DSLs and supports editing through a procedural compiler.


\citet{hu2022} produce a label for each window and support none of these edits.



\begin{table}[t]
\centering
\caption{The number of edited words for five edits: changing the number of floors, changing the number of bays, changing the structure of a window type, changing the attributes of a balcony type and changing the type of an oriel. Each value is the number of edited words in the files a method outputs, averaged over the facades where the edit applies to all three methods (last column).}
\label{tab:edit_dsl}
\setlength{\tabcolsep}{10pt}
\begin{tabular}{@{}lrrrr@{}}
\toprule
& \multicolumn{3}{c}{Edited words $\downarrow$} & \\
\cmidrule(lr){2-4}
Edit & Astra & Astra + our DSL & Ours & \#Facades \\
\midrule
Floor count  & 8.9   & 81.1  & \textbf{1.0}  & 10 \\
Bay count    & 16.8  & 81.4  & \textbf{1.0}  & 10 \\
Window type  & 158.0 & 177.4 & \textbf{12.7} & 10 \\
Balcony type & 170.0 & 157.1 & \textbf{1.9}  & 7 \\
Oriel type   & 64.9  & 55.6  & \textbf{1.9}  & 5 \\
\bottomrule
\end{tabular}
\end{table}

\begin{table}[t]
\centering
\caption{Edited word counts for the five edit types in Tab.~\ref{tab:edit_dsl}, evaluated on the five facades selected for the Astra Ultra comparison. Results are averaged over applicable facades (5 for floors, bays, and windows, and 3 for balconies and oriels). Astra Light and Astra Light + our DSL are evaluated on the same subset rather than the 10 facades of Tab.~\ref{tab:edit_dsl}.}
\label{tab:supp_ultra}
\setlength{\tabcolsep}{12pt}
\begin{tabular}{@{}lrrrrr@{}}
\toprule
& \multicolumn{2}{c}{Astra Light}
& \multicolumn{2}{c}{Astra Ultra}
& \\
\cmidrule(lr){2-3}
\cmidrule(lr){4-5}
Edit & Base & + DSL & Base & + DSL & Ours \\
\midrule
Floor count  & 9.2   & 73.3  & 18.5  & 121.8 & \textbf{1.0}  \\
Bay count    & 13.9  & 73.5  & 23.9  & 120.0 & \textbf{1.0}  \\
Window type  & 146.5 & 141.4 & 176.8 & 85.3  & \textbf{14.6} \\
Balcony type & 138.3 & 93.8  & 133.4 & 34.3  & \textbf{2.4}  \\
Oriel type   & 52.0  & 53.1  & 45.3  & 57.3  & \textbf{2.2}  \\
\bottomrule
\end{tabular}
\end{table}

\section{Layout Evaluation Protocol}
\label{sec:supp_layout}

\begin{figure}
        \centering
    \includegraphics[width=\linewidth]{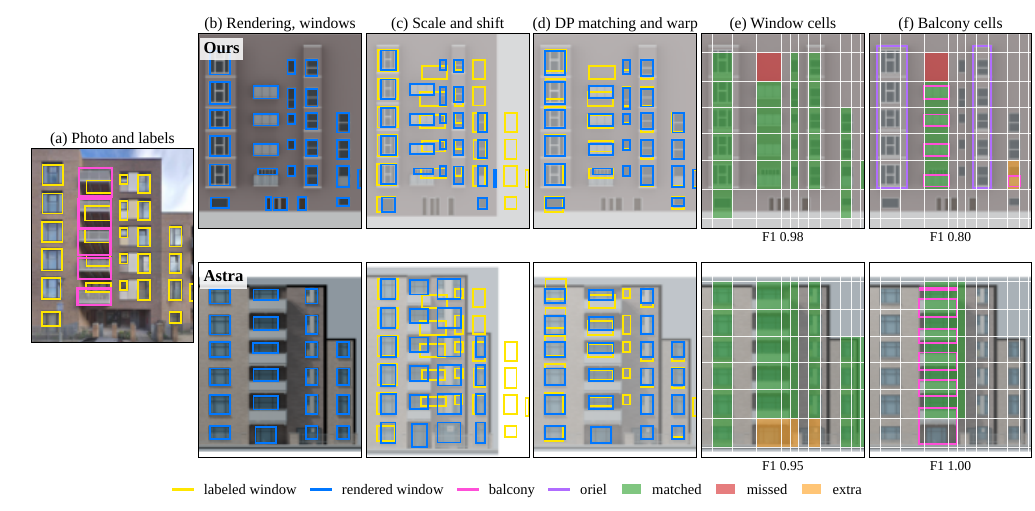}
    \caption{Layout evaluation on one facade, for our output (top) and Astra's (bottom). Windows are detected on each rendering (b) and aligned to the labeled windows by a global scale and shift (c). Rows and columns are then paired by dynamic programming and pinned by a piecewise linear warp (d). Each floor–bay cell is marked as matched, missed or extra for windows (e) and balconies (f). Balconies and oriels are read from the 3D model.
}
    \label{fig:layout_protocol}
\end{figure}

This section defines layout F1. For each floor and bay, layout F1 asks whether the photo and the rendering both hold a window, or both hold a balcony, there.
Figure~\ref{fig:layout_protocol} illustrates the evaluation protocol, and the following subsections describe each step, namely alignment, the floor--bay grid, cell occupancy, balcony boxes from the 3D models, and whole-oriel matching. Every rule applies to both methods in the same way. Under this protocol, our window layout F1 exceeds Astra's by $0.032$, with a 95\% bootstrap interval over facades of $[+0.010, +0.053]$. The balcony difference is $-0.001$, and its interval of $[-0.062, +0.061]$ covers zero. \Cref{tab:supp_bootstrap} lists the result for every comparison.

\subsection{Alignment}
\label{supp:align}
Windows are detected on the rendering and mapped onto the labeled windows of the photo by a scale and a shift per axis. The scale comes from the ratio of window sizes, and each candidate shift places one rendered window row or column on one labeled row or column. We keep the candidate whose windows overlap the labels best, measured by the summed IoU of a one-to-one matching, and refine it. The mapping is computed once from the usable labels and once from all labels, and we keep the one that matches more usable windows. Unusable windows are the shop windows and slit-like side windows of Sec.~\ref{supp:testset}.

A single scale cannot follow a rendering whose floors or columns are spaced differently from the photo, so a piecewise linear warp corrects the mapping. Window rows and columns of the rendering are paired in order with those of the photo, each paired row or column is moved onto its partner, and positions in between are interpolated. Rows are paired by position. Columns are paired so that the summed IoU of their windows is largest, and no paired column may be stretched or squeezed by more than a factor of two relative to the global scale. These pairs only place the rendering. The floors and bays of Sec. F.2 are paired separately.

\subsection{Grid}
\label{supp:grid}
After the alignment, the photo and the rendering are each divided into floors and bays from their own windows. Window rows give the floors and window columns the bays. A balcony or oriel that lies outside every window column adds a bay of its own, but floors come from windows only. The floors of the two images are then paired by position in top-to-bottom order, and the bays in left-to-right order. When the photo has two adjacent bays where the rendering has only one, the two bays are treated as one bay, and the same holds the other way round. For example, the side and front windows of an oriel form two bays in the photo, while the rendering may have a single window column there. On each floor, the two bays then form one cell, which holds a window if either of them does.

A floor left without a partner is merged into a paired floor when at least half of its window height lies within the windows of that floor, as for a window above an entrance that sits higher than the shop windows beside it. A floor offset by more, such as a staircase window half a story above the main rows, stays a floor of its own. Windows on a floor or bay without a partner count as missed in the photo and as extra in the rendering. Detections on rendered parts that are not windows, such as doors, shop fronts or signs, are ignored unless they pair with a labeled window.

\subsection{Cells}
\label{supp:cells}
A cell holds a window if the window belongs to the floor and bay of that cell. A balcony belongs to the floor whose sill line, the median bottom of its windows, lies nearest to the center of the balcony, and to every bay whose window span it covers by at least half. When that floor has no partner in the other image but a paired floor lies within half a window height, the balcony is counted on the paired floor, since both are parts of the same story. A cell is matched when both images hold the element, missed when only the photo does, and extra when only the rendering does. Cells whose labeled windows are all unusable are not scored, although these windows still help form the floors and bays. Layout F1 is computed from the counts summed over all facades.

\subsection{Balconies from the 3D models}
\label{supp:bal_3d}
Balconies of both methods are read from the 3D models rather than detected on the renderings. Each balcony part is ray-cast into the rendering, and the pixels it covers give its box. Our models name every balcony, so each one gives one box. Astra often does not model balconies as separate elements, so its balconies are the parts whose names match a set of keywords.

We tried three sets and use the one that gives Astra the highest score (Tab.~\ref{tab:supp_astra_bal_names}). The strict set contains only balcony, Juliet, terrace, and loggia, and misses balconies that Astra names by their railings. The medium set adds balustrade, railing, guard, and handrail. The broad set further adds terms such as bracket, slab, and parapet, which also match parts that are not balconies.

For both methods, thin vertical supports taller than one and a half windows are dropped, 
a part that holds a stack of balconies is split into one box per floor at vertical gaps of at least 0.8 window heights, and overlapping boxes are merged.
Boxes whose center lies above the top window row or below the lowest one, such as roof parapets and ground fences, are dropped in the labels and the models alike.

\subsection{Oriels}
\label{supp:oriels_layout}
Oriels are compared as whole elements rather than cells. The labeled oriel cells of a photo are joined into one box per oriel. In the models, our oriels are the enclosed balcony objects, and Astra's are the parts that stand more than 0.3 m in front of the wall, together with the parts named as oriels. Pieces thinner than a third of a window are dropped, and stacked pieces of one oriel are joined. Only oriels on the upper floors are compared, so a rendered protrusion that reaches the lowest window row, such as an entrance portal, is not counted. Labeled and rendered oriels are matched one to one when the center of either box lies inside the other.

\begin{table}[t]
\centering
\caption{Astra balcony layout under three name-keyword sets, scored with the final protocol. The medium set gives Astra its highest F1 and is used throughout.}
\label{tab:supp_astra_bal_names}
\small
\begin{tabular}{lccc}
\toprule
Astra balcony name rule & Layout P & Layout R & Layout F1 \\
\midrule
Strict & \textbf{0.821} & 0.612 & 0.701 \\
Medium (used in the paper) & 0.807 & 0.867 & \textbf{0.836} \\
Broad & 0.457 & \textbf{0.896} & 0.605 \\
\bottomrule
\end{tabular}
\end{table}

\section{Runtime Measurement}
\label{sec:supp_runtime}

This section reports wall-clock time per facade for our pipeline and for Astra.
Our pipeline was timed on one workstation with an NVIDIA GeForce RTX 5090 GPU and an Intel Core Ultra 9 285K CPU. Each photo was processed from a cold start, so the times include loading all models, and the last step builds and renders the Blender model. No intermediate result is cached between photos. Depth and the oriel detections are computed anew for every photo. Astra's times were recorded during its runs on two other machines, 46 photos on one and 54 on a laptop, and could not be repeated on our workstation. Although the methods were evaluated on different hardware, Astra's fastest run was still slower than our slowest run (80\,s versus 73\,s). Both methods are timed on all 100 photos.

\section{Failure Cases}
\label{sec:supp_failure}

\begin{figure}[H]
  \centering
  \includegraphics[width=0.9\linewidth]{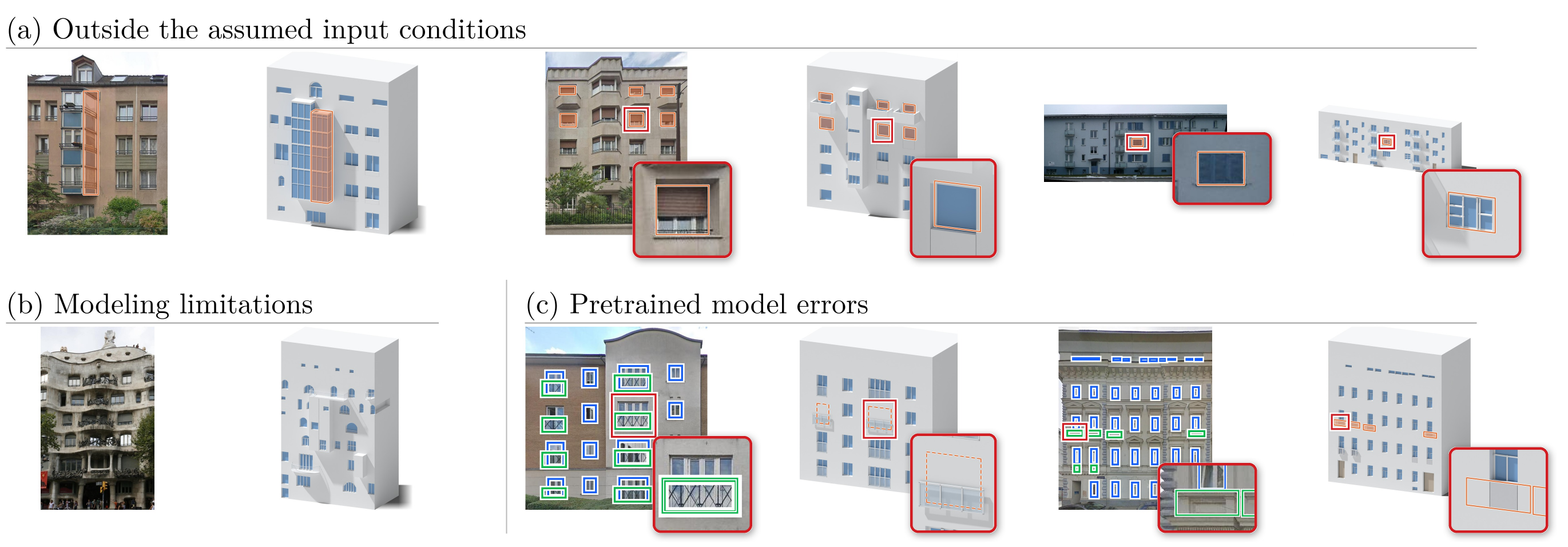}
  \caption{Failure cases, grouped by the limitations in Sec.~\ref{sec:conclusion} of the main paper. Orange fills mark wrong elements, dashed outlines mark missing ones, and red boxes mark the close-up regions. In (c), blue and green boxes are the SAM3 window and balcony detections, and in the right case solid Juliet balconies are shaded darker so that they show against the wall. The cases in (a) and (c) of Fig.~\ref{fig:supp_failure} are test facades. The facade in (b) comes from the extended CMP set~\cite{tylecek2013cmp}, outside our test set. }

  \label{fig:supp_failure}
\end{figure}


\paragraph{Outside the assumed input conditions.} Our method assumes a frontal or near-frontal view of visible elements. In the left case of Fig.~\ref{fig:supp_failure}a, the photo is taken off the front of a glazed oriel, so its side face forms a bay of its own and becomes a second oriel next to the front. In the middle case, lowered roller blinds hide the mullions, and windows with three panes become single panes. In the right case, the slats of closed shutters may be interpreted as window muntins, leading to additional subdivisions in the recovered window structure. Excluding faces off the main facade plane with depth and modeling shutters and blinds apart from windows could address these errors.

\paragraph{Modeling limitations.} Our layout is a planar wall divided into floors and bays, with oriels and balconies attached to it. An undulating facade does not fit this representation (Fig.~\ref{fig:supp_failure}b). Its curved wall becomes flat, the depth variation of the wall is taken for oriels and becomes rectangular blocks, and the free-form balconies are reduced to our parametric balcony shapes.

\paragraph{Pretrained model errors.} Errors of the pretrained segmentation model carry over into our models. In the left case of Fig.~\ref{fig:supp_failure}c, SAM3 misses two windows behind see-through Juliet railings, although both windows are visible. The railings are still detected, so the model places them on a blank wall. In the right case, SAM3 takes the ornament band under the second-floor windows for railings, which adds solid Juliet balconies to the model.

\clearpage
\section{Additional Qualitative Results}
\label{sec:supp_gallery}


\begin{figure}[h!]
\centering
\includegraphics[width=0.85\linewidth,keepaspectratio]{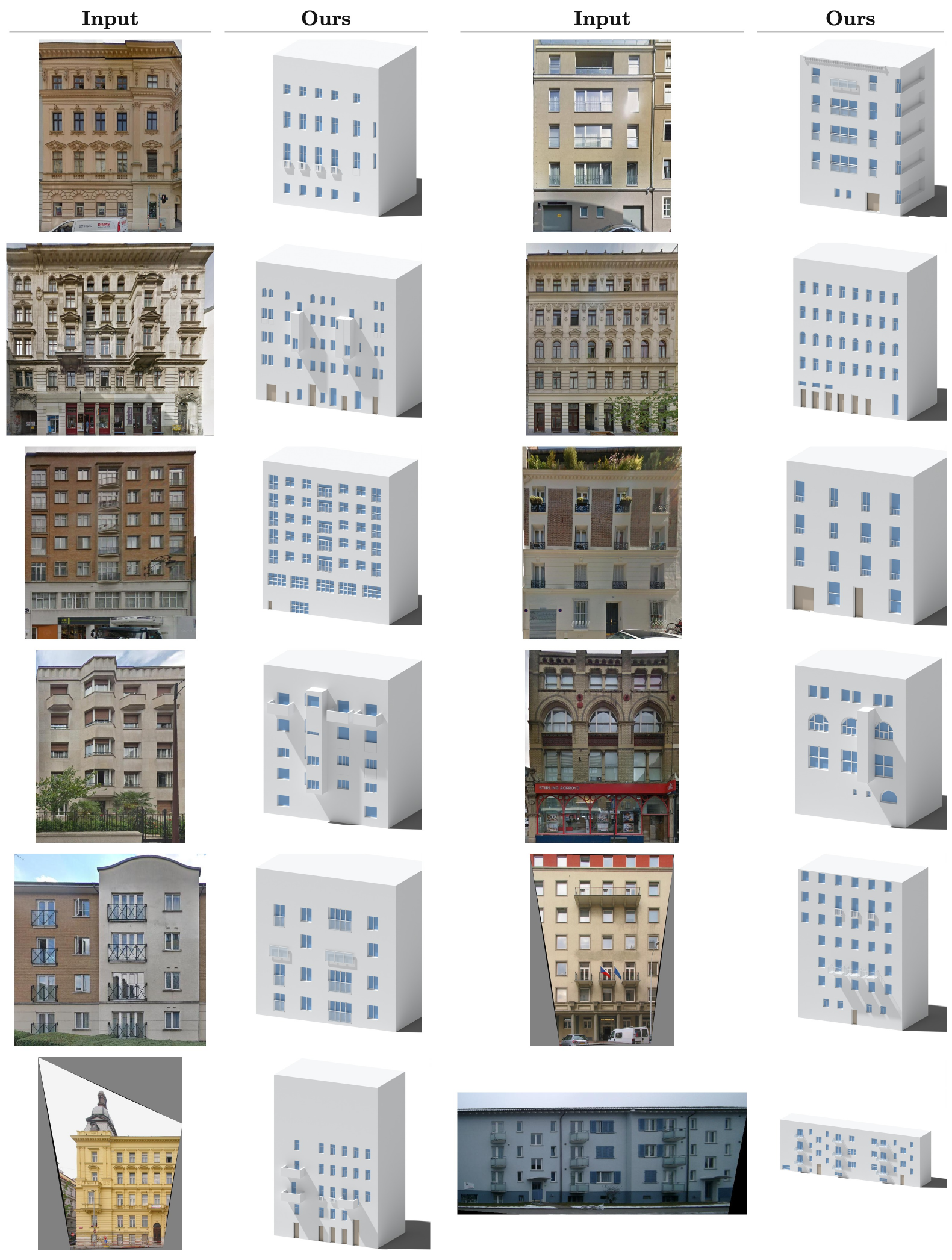}
\caption{Our models for randomly drawn test facades, excluding those of Fig.~\ref{fig:qual}. Each input photo is followed by our model, with two facades per row. Each model is rendered from the same view as in Fig.~\ref{fig:qual}.
}
\label{fig:supp_gallery}
\end{figure}
\clearpage

\end{document}